\documentclass{article}

\usepackage{arxiv}

\usepackage[utf8]{inputenc}
\usepackage[T1]{fontenc}
\usepackage{newtxtext}  % Times text (as arxiv.sty) with matching math
\usepackage{newtxmath}
\usepackage[dvipsnames]{xcolor}
\usepackage{url}
\usepackage{booktabs}
\usepackage{amsmath}
\usepackage{microtype}
\usepackage{graphicx}
\usepackage{etoolbox}
\usepackage[numbers,sort&compress]{natbib}
\usepackage[font=small,labelfont=bf,labelsep=period,
  margin=0.04\textwidth,skip=6pt]{caption}

\makeatletter
\g@addto@macro\@floatboxreset\centering
\makeatother
\usepackage{hyperref}
\hypersetup{colorlinks=true, linkcolor=NavyBlue, citecolor=NavyBlue,
  urlcolor=NavyBlue}
\usepackage{doi}

\usepackage{multirow}
\usepackage{array}
\usepackage{float}
\usepackage[section]{placeins} % floats stay in their section
\usepackage{xspace}
\usepackage{tikz}
\usetikzlibrary{arrows.meta}

\newcommand{\llamea}{LLaMEA\xspace}
\newcommand{\blade}{BLADE\xspace}
\newcommand{\aocc}{AOCC\xspace}

\providecommand{\Description}[2][]{}

\title{Opening the Black-Box Operator: Mechanistic Interpretability for
  LLM-Driven Algorithm Design}

\renewcommand{\shorttitle}{Mechanistic Interpretability for LLM-Driven
  Algorithm Design}

\author{
  Niki van Stein \\
  Leiden Institute of Advanced Computer Science (LIACS)\\
  Leiden University, The Netherlands \\
}

\hypersetup{
  pdftitle={Opening the Black-Box Operator: Mechanistic Interpretability
    for LLM-Driven Algorithm Design},
  pdfkeywords={Automated algorithm design, large language models,
    mechanistic interpretability},
}

\begin{document}
\maketitle

\begin{abstract}
Large language models made it possible to design metaheuristics automatically. These automated algorithm design methods use these language models as a black-box variation operator. Unlike classical evolutionary operators, we do not know what information it uses or how to control it. In this work, we open this operator with mechanistic interpretability, reading and editing the model's activations while it generates optimization heuristics. We investigate what it \emph{knows}, what it \emph{listens to} and how to \emph{control it}.
We can read from the model's state of the code it writes, if a generated algorithm will crash or not (AUROC 0.85) and this transfers to an unseen problem.
We also show that the models do not act on the score of a single parent, they mostly follow the parent code and the error trace in the prompt. 
Finally, we propose to steer the language model mechanistically to generate either more exploration or exploitation focused algorithms. Steering towards exploitation narrows the design space and lowers performance on MA-BBOB ($-0.19$ \aocc), while exploring after an unsteered start improves it. Which steering strength and direction help depends on the problem. Steering gives us a continuous parameter to control next to the prompt and the temperature.

\end{abstract}


\section{Introduction}\label{sec:intro}

Large language model (LLM) driven automated algorithm design (AAD) generates and evolves optimisation heuristics using an LLM as the variation operator~\cite{vanstein2025llamea,liu2024eoh,romeraparedes2024funsearch,ye2024reevo,novikov2025alphaevolve}. The model iteratively receives parent algorithms and feedback to generate offspring, which are evaluated and selected for the next population.

Unlike classical variation operators, where researchers know both what information is used (parent encoding, fitness, and a few parameters) and how to adapt it~\cite{rechenberg1973,10.1162/evco_a_00325}, the LLM operator remains a black box. Its input spans thousands of tokens, generated algorithms can crash, and control is limited to prompt wording and sampling temperature.

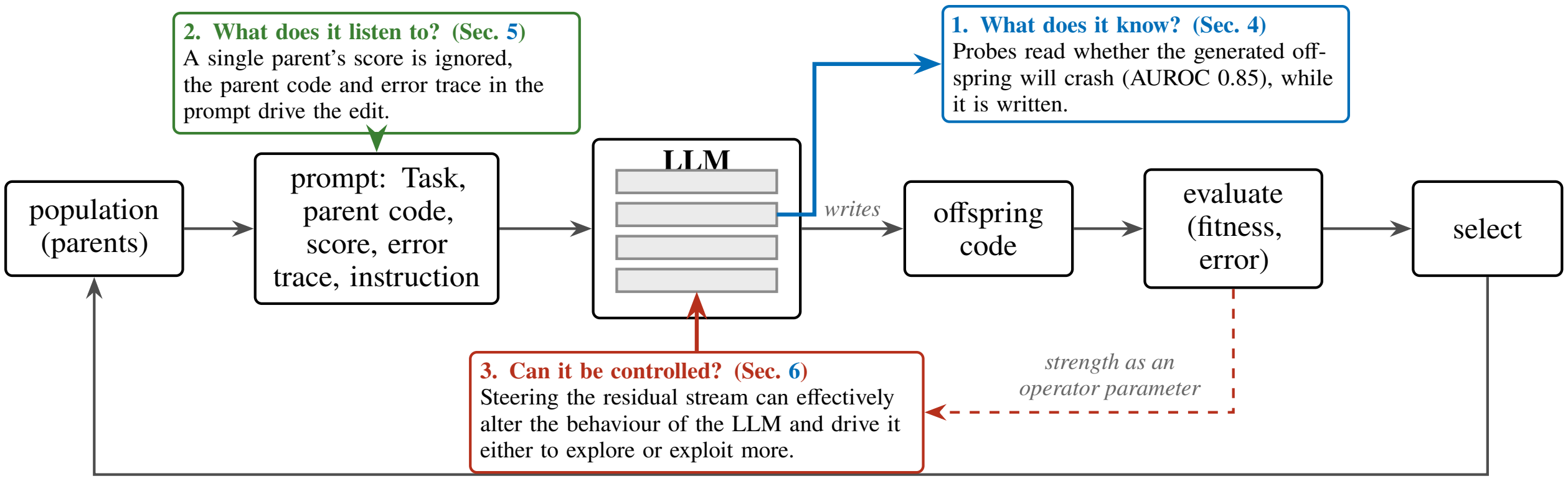
\begin{figure}[t]
  \centering
  %% Overview figure (Fig. 1), TikZ; \input in the introduction.
\begin{tikzpicture}[
  font=\footnotesize, >=Stealth, thick,
  box/.style={draw, rounded corners=2pt, align=center, inner sep=4pt,
    minimum height=1.0cm},
  tap/.style={draw, rounded corners=2pt, align=left, inner sep=3pt,
    text width=4.1cm, font=\scriptsize},
  flow/.style={->, black!70},
  lab/.style={font=\scriptsize\itshape, black!60}]
  % the loop
  \node[box, text width=1.6cm] (pop) at (0,0) {population\\(parents)};
  \node[box, text width=2.3cm] (prompt) at (3.0,0)
    {prompt: Task, parent code, score, error trace, instruction};
  % the LLM as a stack of layers
  \node[box, minimum width=2.2cm, minimum height=1.9cm] (llm) at (6.4,0) {};
  \node[font=\footnotesize\bfseries, anchor=north] at (llm.north) {LLM};
  \foreach \y/\n in {-0.55/1, -0.2/2, 0.15/3, 0.5/4}
    \draw[black!45, fill=black!8] (5.55,\y-0.12) rectangle (7.25,\y+0.12);
  \node[box, text width=1.5cm] (offspring) at (9.5,0) {offspring\\code};
  \node[box, text width=1.6cm] (eval) at (12.1,0) {evaluate\\(fitness, error)};
  \node[box, text width=1.3cm] (sel) at (14.8,0) {select};
  \draw[flow] (pop) -- (prompt);
  \draw[flow] (prompt) -- (llm);
  \draw[flow] (llm) -- node[lab, above] {writes} (offspring);
  \draw[flow] (offspring) -- (eval);
  \draw[flow] (eval) -- (sel);
  \draw[flow] (sel.south) -- ++(0,-2.1) -| (pop.south);
  % read tap
  \draw[->, NavyBlue, very thick] (7.25,0.15) -- ++(0.4,0) |- (9.0,1.75);
  \node[tap, draw=NavyBlue, anchor=west] (read) at (9.0,1.75)
    {\textbf{\color{NavyBlue}1. What does it know? (Sec.~\ref{sec:reading})}\\ Probes read
     whether the generated offspring will crash (AUROC 0.85),
     while it is written.};
  % listen tap
  \node[tap, draw=OliveGreen, anchor=south] (listen) at (3.0,1.0)
    {\textbf{\color{OliveGreen}2. What does it listen to? (Sec.~\ref{sec:listening})}\\
     A single parent's score is ignored, the parent code and error
     trace in the prompt drive the edit.};
  \draw[->, OliveGreen, very thick] (listen.south) -- (prompt.north);
  % write tap
  \node[tap, draw=BrickRed, anchor=north, text width=4.6cm] (write) at (6.4,-1.3)
    {\textbf{\color{BrickRed}3. Can it be controlled? (Sec.~\ref{sec:steering})}\\ Steering the residual stream can effectively alter the behaviour of the LLM and drive it either to explore or exploit more.};
  \draw[->, BrickRed, very thick] (write.north) -- (6.4,-0.67);
  % strength adaptation from offspring success
  \draw[->, BrickRed, dashed] (eval.south) |- node[lab, pos=0.7, above,
    align=center] {strength as an\\operator parameter}
    (write.east);
\end{tikzpicture}
  \caption{Opening the LLM operator of an AAD loop. We
    \emph{read} the residual stream while the model writes an offspring algorithm
    (Sec.~\ref{sec:reading}), edit the \emph{prompt} counterfactually to
    see what drives the edit (Sec.~\ref{sec:listening}), and
    \emph{write} a direction derived from the activations into the residual stream,
    with a steering strength that acts as an operator parameter
    (Sec.~\ref{sec:steering}).}
  \Description{Diagram of the LLaMEA loop: Population, prompt, language
    model drawn as a stack of layers, offspring code, evaluation and
    selection, with an arrow back to the population. A probe reads from
    a middle layer and predicts crashes; counterfactual
    edits act on the prompt; a steering vector is added to a layer with
    a strength controlled by the success of the evaluated offspring.}
  \label{fig:overview}
\end{figure}

Mechanistic interpretability offers tools to open this black box: Linear probes~\cite{alain2016probes} and sparse autoencoders (SAE)~\cite{bricken2023monosemanticity,cunningham2024sae} \emph{read} internal activations, counterfactual inputs and attribution graphs~\cite{ameisen2025circuits} trace input influence, and activation steering~\cite{turner2023actadd,rimsky2024caa,zou2023repe} \emph{writes} to activations to shift behaviour without altering the prompt. Applying these tools to an evolutionary operator for the first time, we answer three cumulative questions (Fig.~\ref{fig:overview}):
\begin{enumerate}
  \item \textbf{What does the operator know} while generating a new algorithm? (Sec.~\ref{sec:reading})
  \item \textbf{What does it listen to} in the prompt? (Sec.~\ref{sec:listening})
  \item \textbf{Can it be controlled from the inside} via an activation-derived parameter? (Sec.~\ref{sec:steering})
\end{enumerate}

We investigate these questions using Qwen3-8B (with replications on Qwen3-14B and Gemma-3-12B) inside \llamea~\cite{vanstein2025llamea}, executed reproducibly via \blade~\cite{blade2025} across more than $100\,000$ generated algorithms. Experiments span the many-affine black-box optimization benchmark (MA-BBOB)~\cite{vermetten2025mabbob} plus three 20-D BBOB functions and a photonics design problem to test generalisation. Our main contributions are:
\begin{itemize}
  \item \textbf{Internal states predict offspring crashes} (Sec.~\ref{sec:reading}). Activations during code generation predict runtime crashes better than code text, static linters, search history, or a second model reading the finished code, transferring to unseen problems.
  \item \textbf{Single-parent fitness is ignored} (Sec.~\ref{sec:listening}). Across three LLMs, single-parent edits follow the parent code and (in two models) its error trace, ignoring the reported score. With multiple ranked parents, scores matter via both their values and listing order.
  \item \textbf{The design space can be steered internally} (Sec.~\ref{sec:steering}). Activation steering shifts generated algorithm families between exploratory (population-based) and exploiting heuristics across problems and models. In the loop, steering toward exploitation narrows diversity and degrades MA-BBOB performance, whereas steering toward exploration after an unsteered start improves it, though optimal settings are problem-dependent.
\end{itemize}

All generated algorithms, logs, activations, and labels are available on Zenodo~\cite{anonymous_2026_24558495}, and our code, prompts, and confirmation plans are in our anonymised repository: \url{https://anonymous.4open.science/r/MECH/}.
\section{Background and Related Work}\label{sec:related}

%\paragraph{The LLM as a variation operator.}
Using an LLM to vary programs started with Evolution through
Large Models~\cite{lehman2022elm}, which replaced the hand-crafted mutation operators of genetic programming with an LLM that
\emph{understands} the code it edits. AAD
turned this idea into complete search methods. FunSearch~\cite{romeraparedes2024funsearch}
combines an LLM mutation operator with an island model, Evolution of
Heuristics (EoH)~\cite{liu2024eoh} evolves thoughts and code together,
ReEvo~\cite{ye2024reevo} adds reflection, and MCTS-AHD~\cite{zheng2025mctsahd}
replaces the population by a tree search to avoid premature convergence.
\llamea~\cite{vanstein2025llamea} runs an elitist $(\mu+\lambda)$
evolution strategy over complete optimisation algorithms, with refine,
new and simplify prompts, and AlphaEvolve~\cite{novikov2025alphaevolve}
scales the approach to large code bases. With so many methods, stochastic LLMs and high computational costs, fair
comparison has become a problem in itself~\cite{van_stein_2026_24276212},
which the \blade~\cite{blade2025} and LLM4AD~\cite{liu2024llm4ad}
toolboxes address with common problems and logging. These AAD methods differ in
their prompts, population sizes and selection rules, but they share one design choice: The LLM is the variation operator, and it is treated as a black box.

%\paragraph{Understanding the loop from the outside.}
Because the operator is opaque, our understanding of it has been built
from what goes in and what comes out. At the level of the generated
algorithms, code features, abstract syntax trees and code-evolution
graphs~\cite{vanstein2025ceg} and the search behaviour of the generated
optimisers~\cite{10.1007/978-3-032-15635-8_23} describe how the search
moves through the space of algorithms. At the level of the run, trajectory studies
relate the success of an LLM as optimiser to how often it makes
improvements and how well it refines its parent~\cite{zhang2026good},
and replaying search states with interventions on the model or the
prompt context shows what the edits actually
change~\cite{pelleriti2026evolutionary}. Without selection, repeated LLM
mutation falls back on a small set of program structures and is
sensitive to prompt wording and model~\cite{mutationwithoutvariation2026}.
Two of these results bear directly on what the operator uses from its
prompt: Hiding the scores in an AAD loop changes
the outcome little, whereas selecting which programs are shown matters
a lot~\cite{deltaevolve2026}. What we can do about it is limited to the harness (what we can control outside the LLM). The prompt wording, the sampling temperature, or the search
structure can be changed. For example, LMEA raises the temperature when the search
stagnates~\cite{liu2023lmea}, a form of step-size control, and recent work counters the loss of diversity in LLM-driven evolution with search at several temperatures~\cite{evodiverse2026}. All
of these studies and controls act on the operator from the outside. None of them
tells us what the operator represents while it writes, or gives it a parameter inside the model that we can control.

%\paragraph{Opening the operator.}
\emph{Mechanistic interpretability} offers tools to open up the black-box LLM.
An LLM writes its output one token at a time. For each token, every
layer of the model holds a vector of a few thousand numbers called the
\emph{residual stream}: The model's internal state, from which the next
token is computed. A \emph{probe}~\cite{alain2016probes} is a linear
classifier or regression model trained on these vectors to predict a
label, such as whether the generated code will crash. If it predicts
better than baselines that see only the input and output, the information is represented inside the model. A \emph{sparse autoencoder}
(SAE)~\cite{bricken2023monosemanticity,cunningham2024sae} rewrites the
state as a sparse combination of many learned directions. Many of these
\emph{features} have a readable meaning (one may, for
instance, fire on particle-swarm code). \emph{Attribution
graphs}~\cite{ameisen2025circuits} trace which input tokens and features
drive an output. \emph{Activation
steering}~\cite{turner2023actadd,rimsky2024caa,zou2023repe} adds a
vector to the state while the model generates. This is often the difference of
mean states between contrasting prompts. Steering is
the closest thing to a mutation parameter in EC. The vector sets a direction
in which the model's output changes, and its length can be seen as a step size.
For code models, this
toolbox has produced two lines of work. The first reads correctness from
the model's state: A correctness representation found by contrasting
correct and incorrect code~\cite{ribeiro2026llms}, SAE directions that
detect errors more reliably than they certify correct
code~\cite{tahimic2025sae}, in-process assessment during
generation~\cite{openia2025}, and even before generation, from
the last prompt token~\cite{dicicco2026before}. The second line of work is about steering;
steering vectors that correct type predictions~\cite{lucchetti2024steering}
or select the programming language and library~\cite{rahman2026steering}.
Outside code, steering has also been proposed to counter diversity collapse in
reasoning~\cite{stars2026}, and a constant steering strength is known to
risk destabilising the generation~\cite{xie2025saesteering}. These studies judge the effect on a single generation, whether the produced algorithm is correct or uses the requested library. We probe and steer a generator that is
embedded in an AAD loop, and measure the effect downstream, on the search: Which algorithms are designed, when do they fail, and how can we control exploration and exploitation in the AAD loop itself.

% Huang et al.~\cite{huang2026heuristicselectionautomatedalgorithm} use attention-based attribution to see which parts of the prompt the LLM attends to in algorithm design; we use counterfactual prompts and attribution graphs to test which parts change the generated algorithm.
\section{Experimental Setup}\label{sec:setup}

%\paragraph{Loop and main problem.}
We run \llamea with a $(4+12)$ configuration, and its three default mutation prompts (\emph{refine} a parent,
write a \emph{new} algorithm, \emph{simplify} a parent). Unless stated otherwise, a run evaluates 100 generated algorithms. Our main problem set is MA-BBOB~\cite{vermetten2025mabbob} in 5-D on $10$ training instances,
with a budget of $2000\cdot D$ function evaluations. The fitness is the
area over the convergence curve (\aocc) of the best-so-far log-precision
in $[10^{-8},10^{2}]$, averaged over instances~\cite{eafecdf}. 
%\blade scores an algorithm that overspends its budget with 0, which affected 84\% of the algorithms in a pilot and collapsed the fitness labels, so we truncate the run at the budget instead.

%\paragraph{Generator and instrumentation.}
The main LLM used is Qwen3-8B~\cite{qwen3} with thinking disabled and
temperature $0.8$. We replicate the reading results with Qwen3-14B and
Gemma-3-12B-it~\cite{gemma3}. A hooked wrapper around the model records the residual-stream activations at every layer, for the prompt and for the generated code, and can add steering vectors at chosen layers. 
All experiments use the same random seeds, so counterfactual and steered generations can be compared.

%\paragraph{Labels.}
For every generated algorithm we record whether it crashes (and the
exception type), whether it exceeds its budget, its fitness, and whether
it improves on its parent. Algorithmic concepts (population, differential evolution (DE), particle swarm, crossover, covariance matrix adaptation, \dots) are labelled from code patterns: Each of $18$
concepts is detected by a pattern on the code, with comments and strings
removed (Table~\ref{tab:concepts} in Appendix~\ref{app:concepts}). The
set of concepts found in an algorithm $a$, $c(a)\subseteq\mathcal{C}$, is
its \emph{family}, so two algorithms belong to the same family if they contain exactly the same concepts. The number of families of a run is $|\{c(a) : a \in \text{run}\}|$, over all algorithms the run generates,
failed ones included. Search
behaviour is measured from the evaluations of the generated algorithm (as in~\cite{blade2025}): Exploration~\% (mean pairwise distance between the evaluated points, in
blocks of $500$ consecutive evaluations, as a percentage of that of uniform random search over the domain), intensification (share of evaluations
within 10\% of the domain width of the final best point), and the time of the last improvement.
\emph{Concept diversity} is the mean pairwise Jaccard distance between
the concept sets of a run's $n$ algorithms,
$D = \binom{n}{2}^{-1}\sum_{i<j}\bigl(1 - \frac{|c(a_i)\cap
c(a_j)|}{|c(a_i)\cup c(a_j)|}\bigr)$, with two empty sets counting as
identical.

\paragraph{Generalisation problems.}
To test whether our findings generalise, we use four black-box problems that the probes and directions were not derived from. Three BBOB
functions~\cite{hansen2009bbob} in 20-D cover different landscapes: $f_{2}$
(separable ill-conditioned ellipsoid), $f_{9}$ (rotated Rosenbrock), and $f_{20}$
(Schwefel, multimodal with weak global structure). Mini-Bragg, a
10-layer photonic reflector from \blade, adds a real-world simulation
problem beyond benchmark functions. Each BBOB function gets its own experiment with budget $2000\cdot D$ and \aocc on the log regret. We widen the upper bound of the \aocc window per function ($10^{3}$,
$10^{8}$ and $10^{6}$ for $f_{20}$, $f_{2}$ and $f_{9}$ respectively) so that working code is not
scored 0. Runs train on 5 instances (10--14), and the final best algorithm of each run is validated on 16 held-out instances (15--30). The prompt does not describe the function or other identifiers the LLM could exploit.

% \paragraph{Sandbox fixes.}
% Building these problems exposed issues that change the failure
% statistics AAD papers report. \blade executes generated code with
% separate global and local namespaces, which hides module-level imports
% and helper functions from the algorithm's class and causes a
% \texttt{NameError} at run time. Some packages the prompts allow were
% missing (scipy and scikit-learn for MA-BBOB, \texttt{six} for the
% photonics simulator), the photonics \aocc window compressed every score
% into 0.20--0.28, and the problem description was dropped from the
% \llamea prompt. Fixing the namespace and the packages alone cuts the
% failure rate of one family of generated initialisation code from 100\% to
% 29\%. All experiments use the fixed sandbox.\todo{report to the benchmark
% maintainers and cite the fix anonymously}

\paragraph{Experiments and statistics.}
Table~\ref{tab:campaigns} (Appendix~\ref{app:experiments}) lists all experiments. Differences between configurations
are paired by seed and reported with 95\% bootstrap confidence intervals over seeds. Probes are evaluated with nested leave-one-run-out cross-validation.

\section{What the Operator Knows}\label{sec:reading}

A classical operator knows nothing about its offspring before they are
evaluated. We investigate whether the LLM operator does: Whether the outcome (fitness) of
the offspring algorithm is represented in
the model's state while it writes the code.

\subsection{The outcome of the offspring}
To answer this question, we fit linear probes~\cite{alain2016probes} (ridge regression) on the residual
stream of every layer at three positions: The last prompt token (before the model writes), the mean over the prompt, and the mean over the generated code. Each probe is compared with stacked baselines that use
what an AAD method could know without opening the model, including search
metadata (operator, generation, parent fitness and outcome), the code
text (TF-IDF) and the model's output uncertainty (mean log-probability
and entropy of the generated tokens). Layers are selected inside nested leave-one-run-out folds, and probes on shuffled labels provide a baseline probe.
We report the area under the ROC curve (AUROC) which is the probability that a
randomly chosen crashing algorithm receives a higher score than a randomly
chosen working one, so 0.5 is chance and 1 means a perfect ranking.

\begin{figure}[t]
  \centering
  \includegraphics[width=0.62\textwidth]{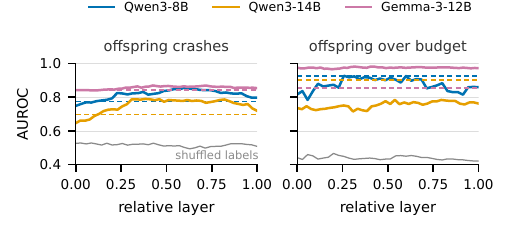}
  \caption{Decodability of the offspring algorithm's outcome from the generator's
    state while it writes the code (mean over the generated tokens), per
    relative layer for three LLMs. Dashed: Metadata and code text combined. Grey: Qwen3-8B probe on shuffled labels. Curves: 5-fold grouped
    cross-validation per layer.}
  \Description{Two line plots of probe AUROC against relative layer.
    Left, crashes: The Qwen3-8B probe rises from 0.75 to 0.85 in the
    middle layers, above its baseline at 0.77; Qwen3-14B reaches 0.79
    against 0.70; Gemma-3-12B 0.87 against 0.84. Right, over budget: The
    probes reach 0.93 (Qwen3-8B) and 0.98 (Gemma) and the baselines are
    almost as high; the Qwen3-14B probe stays below its baseline.}
  \label{fig:probes}
\end{figure}

The results are shown in Figure~\ref{fig:probes} and Table~\ref{tab:incremental}. Whether the generated algorithm will crash is decodable from the mean state over the generated code with AUROC $0.85$ (Qwen3-8B, layers 15--25), against $0.71$ for the best single baseline and $0.77$ for metadata and text combined.
The probe adds +0.08 (95\% CI 0.05 to 0.11) on top of both, and as much on top of a static linter, which finds only 7\% of the crashes (Appendix~\ref{app:reading}). Before the
model writes (at the last prompt token) the crash is barely predictable ($0.65$). So the failure is decided while the code is being written. The signal appears early in the writing process: The mean over the first 10\% of the code tokens already reaches $0.77$. Part of the prediction power lies in the output code itself: The same model reading only the finished code, without the prompt, reaches $0.81$ for Qwen3-8B, and 0.77 for Gemma-3-12. The probe adds
+0.04 (CI 0.003 to 0.077) and +0.07 (CI 0.03 to 0.12) respectively.
Asked directly whether the code will crash (zero-shot with log-odds of answering yes as score), both models barely beat chance (0.60 and 0.61 respectively). So we can conclude that the information is in their state, not in what code they generate.
The probe's gain over metadata and text holds in Qwen3-14B  and Gemma-3-12B. Whether the  generated algorithm will exceed its evaluation budget is decodable with AUROC $0.94$ (87\% of the offspring exceed it), but mostly because it is inherited from the parent. Metadata on the parent already reaches $0.91$, and the probe adds only $+0.03$. The
parent's fitness is represented from the middle layers on (Spearman
$\rho\approx0.8$), but whether the offspring will improve on its parent
is not predictable beyond metadata in any model. (See Fig.~\ref{fig:probes-all} and also  Appendix~\ref{app:reading}).

Single features of public sparse autoencoders for Qwen3-8B~\cite{qwenscope} also carry part of the
crash signal. One layer-21 feature fires on 55\% of the uses of the objective function outside
its scope and never on uses inside it. It is not just correlated with the error: Steering on it raises the rate
of undefined names from 5\% to 30\% ($+0.26$, CI 0.19 to 0.33), against
$+0.09$ (CI 0.04 to 0.15) for a random direction baseline.

\subsection{Using what the model knows for pre-screening}
A probe that predicts failure could be used to save evaluations. For this purpose, we froze the Qwen3-8B failure probe and a fixed threshold, and ran \llamea with a
pre-screen. An offspring algorithm whose score exceeds the threshold will not be evaluated and returns with a rejection message instead. 

To test whether the pre-screen hurts the search, we ran LLaMEA on MA-BBOB with and without it, from the same initial state per seed. The
variance observed from a first $12$ seeds set the number of seeds we need for proper statistical analysis. We then ran $24$ more runs, and compare the best AOCC
over all $36$. The pre-screen
is meant to save evaluations, not to improve the result, so we test for non-inferiority with a margin of $0.10$ AOCC, a one-sided paired $t$-test rejects the hypothesis that the pre-screen loses more than that.
The margin is wide because runs diverge (paired SD 0.23). A tighter margin would need over 70 runs. Flagged offspring count against the budget as
failed, so the pre-screen saves evaluations but not LLM calls.

On these seeds the probe reaches AUROC 0.84--0.86; it flags 23\% of
the offspring and catches 67\% of the failures (Table~\ref{tab:prescreen}).
About half of the flagged offspring would have worked.
The pre-screen skips 20.8\% of the evaluations. The best \aocc is 0.591 with
the pre-screen and 0.628 without (difference $-0.037$, 90\% CI $-0.096$ to
$0.023$, $p=0.041$): Non-inferior with no two-sided difference (Wilcoxon $p=0.25$). Rules that adapt the cutoff (one per mutation prompt, a calibrated
failure probability, or a running quantile of recent scores) do not improve on the single fixed threshold on MA-BBOB (Table~\ref{tab:prescreen-rules}).

The probe's ranking also transfers to a new problem without retraining.
On single generations for Bragg (Sec.~\ref{sec:transfer}), the frozen
MA-BBOB probe reaches AUROC 0.70, close to a probe refit on Bragg itself
(0.72) and far above the code only baseline (0.46). Skipping the top 21\% of
offspring by score would remove offspring that indeed fail in 85\% of the
cases, against a base rate of 59\% (Table~\ref{tab:prescreen-transfer}). While the ranking transfers,
the threshold does not: 59\% of the Bragg offspring fail, against 19\% on
MA-BBOB, so the MA-BBOB threshold skips all of them without recalibrating the threshold.

\paragraph{Is the pre-screen worth it?}
On MA-BBOB, hardly. We timed all 3,600 offspring of the runs without the
pre-screen (Table~\ref{tab:smoke}): A failing offspring costs 2.7\,s
(median) and a working one 4.9\,s, so even an oracle that skips exactly
the failures saves only 12\% of the evaluation time, against about
157\,s to generate an algorithm. A smoke test on one instance for 100
function evaluations catches 85\% of the failures and loses almost no working
algorithm. The probe pays off when a single evaluation is expensive and
cannot be truncated, which is more often the case in real-world settings.

Finally, we ran the frozen probe inside the loop on Bragg, 12 new seeds
with and without the pre-screen, with a running-quantile threshold (the
top 21\% of the last 24 scores). On the runs without the pre-screen, the probe
reaches AUROC 0.81. With it, 16.6\% of the evaluations are skipped at 57\%
precision, catching 37\% of the failures (failure rate 26\%), and the best fitness stays about the same
($-0.016$, 95\% CI $-0.11$ to $+0.09$), without using any labels from that loop.

\begin{table}[htbp]
  \caption{Pre-screen with a frozen failure probe, \llamea on MA-BBOB,
    36 seeds not used to train the probe, paired with runs without the
    pre-screen. Failure rates include the flagged offspring.}
  \label{tab:prescreen}
  \small
  \begin{tabular}{lrr}
    \toprule
    & no pre-screen & pre-screen\\
    \midrule
    Best \aocc, mean (median) & 0.628 (0.583) & 0.591 (0.575)\\
    Failure rate of all generated offspring & 16.5\% & 17.1\%\\
    Evaluations skipped & 0 & 20.8\%\\
    \bottomrule
  \end{tabular}
\end{table}

The operator thus represents whether its
offspring will crash and the fitness of the parent. What it does not reveal is which parts of its prompt it actually uses to produce the offspring, which we turn to next.

\section{What the Operator Listens To}\label{sec:listening}

The input of a classical operator is fixed to a parent and some 
parameters. The input of the LLM operator is a prompt of thousands of
tokens, containing the task, the parent code, its score, its error trace
and the mutation instruction. AAD methods engineer this prompt on the
assumption that the model uses all of it. We test this assumption by
changing one part of the prompt at a time and observing what changes in
the output.

\paragraph{Method.}
We take $192$ parent prompts and rewrite their feedback in several ways:
Deleting the error trace, replacing it by a generic message, setting the
score to a different value, or deleting the feedback altogether. For each
variant we generate four offspring using the same seeds, so that
the generations of two variants differ only through the change in the
prompt ($4\,180$ evaluated offspring in total,
Table~\ref{tab:counterfactual}). In addition, we trace attribution
graphs~\cite{ameisen2025circuits} from the first edited token (the first
token where the offspring departs from its parent) back to the prompt, to see
which input carries the influence (Appendix~\ref{app:reading},
Table~\ref{tab:attribution}).

%\paragraph{The model uses the error trace.}
For a crashed parent, deleting the error trace raises the failure rate of
the offspring from 43\% to 66\% ($+0.22$, 95\% CI 0.14 to 0.33), and a generic
error message recovers only part of the effect. The attribution graphs
agree with this finding, where the offspring fixes the line named in the error, the error
trace's share of the influence on the edit token is 61\% higher than on a
copied token of the same response (14 of 16 pairs), and the parent
code's share is 38\% lower. In absolute terms the trace carries only
about 2\% of the influence, against 52--64\% for the response written so
far. So, it steers the tokens of the fix, not the whole rewrite. 
%The graphs explain little of the computation (replacement score 0.11), so they support this reading but do not prove it.
Figure~\ref{fig:attribution-heatmap} shows one such fix token by token,
and the anonymised repository contains eight of these graphs in an
interactive viewer.

%\paragraph{The model ignores the score.}
For a working parent, setting its score to 0.01 or 0.90, or deleting
the feedback, changes neither the failure rate nor the fitness of the
offspring: Equivalence tests exclude fitness changes beyond 0.015 to
0.031 \aocc, against $-0.044$ for deleting the error trace. A score of 0.01
only makes the offspring slightly less similar to its parent
(Appendix~\ref{app:reading}). The internal readout of the parent's fitness moves only 
$\pm0.04$. Steering along the fitness representation changes how much of
the parent is rewritten but not the outcome.

%\paragraph{The result holds in other models, with exceptions.}
The replication on Qwen3-14B and Gemma-3-12B
(Table~\ref{tab:cf-models}) confirms the main observations. No model uses the written score, Gemma's failures rise slightly with
a low score ($+0.08$), but this is one of many effects we tested. The
error trace is used by Qwen3-14B as by Qwen3-8B ($+0.24$ failures without
it), but not by Gemma, which does read the trace (it repeats the same
exception more often without it) but whose failure rate does not change.
Within one generation, the score of a single parent does not change the
outcome in these models at all. The parent code and, depending on the model, the error trace drive the edit.

However, when multiple parents are involved, such as in EoH or FunSearch, where parents are ranked by score or when multiple parents are added to a crossover instruction, the score does matter.
We analysed $36$ prompts in \llamea's format with four working parents and the instruction to combine them, and generated four offspring per variant ($576$ evaluated offspring).
With the true scores and the best parent listed first, the offspring is
closer to the truly best parent than to the truly worst (code
similarity $0.78$ against $0.46$). Reversing the scores, and with them
the listing order, halves this difference ($-0.15$, 95\% CI $-0.20$ to
$-0.11$) and lowers the fitness of the working offspring by $0.05$
\aocc{} (CI $0.03$ to $0.09$). Reversing only the scores, with the order
kept, has a third of this effect on the similarity ($-0.05$) and lowers
fitness by $0.025$ (CI $0.004$ to $0.047$). Removing the scores does not
change fitness significantly ($-0.010$, CI $-0.028$ to $0.008$). With
several parents, the scores thus matter, through the numbers and, more
strongly, through the order in which they put the parents (which seem to 
include a preference for the parent listed first) (Appendix~\ref{app:reading}).

\paragraph{Consequences for AAD methods.}
This has two consequences for LLM-driven AAD in general. First, feedback is useful where it carries information that the model can act on. The error trace tells the model
what to fix, while the score of a single parent tells it nothing that it uses. In a single
generation, the selection pressure of the loop seems to lie in which
parents are shown and in what order, more than in the fitness reported about them. This finding is consistent with ablations in AlphaEvolve-style loops~\cite{deltaevolve2026}. Second, the prompt is a coarse control channel: Parts of it are ignored, and an
explicit instruction moves the code but also imprints its wording on it
(Sec.~\ref{sec:loop}). This motivates us to explore controlling the operator from the
inside instead.

%% copied from ../sections/gen (generated by figures/make_appendix.py), restyled for arXiv
\begin{table}[htbp]
  \caption{Counterfactual prompts (Qwen3-8B, 96 queries per variant, 4 replicates with common random numbers). Effects are paired differences to the unchanged prompt with 95\% bootstrap CIs. Bold: CI excludes 0. Similarity is the change in code similarity of the offspring to its parent (smaller means a larger rewrite).}
  \label{tab:counterfactual}
  \small
  \setlength{\tabcolsep}{5pt}
  \begin{tabular}{lrllr}
    \toprule
    Variant & fail (full) & $\Delta$ fail & $\Delta$ score & $\Delta$ sim.\\
    \midrule
    crashed parent: error trace deleted & 0.43 & \textbf{+0.22} [+0.14, +0.33] & \textbf{$-$0.044} [$-$0.080, $-$0.019] & $-$0.06\\
    crashed parent: generic error message & 0.43 & \textbf{+0.16} [+0.09, +0.25] & \textbf{$-$0.025} [$-$0.047, $-$0.004] & $-$0.03\\
    scored parent: feedback deleted & 0.13 & +0.02 [$-$0.04, +0.07] & +0.003 [$-$0.019, +0.023] & +0.00\\
    scored parent: score set to 0.01 & 0.13 & +0.01 [$-$0.02, +0.05] & $-$0.003 [$-$0.017, +0.015] & $-$0.02\\
    scored parent: score set to 0.90 & 0.13 & +0.02 [$-$0.03, +0.08] & $-$0.012 [$-$0.035, +0.012] & $-$0.00\\
    scored parent: budget message added & 0.12 & +0.02 [$-$0.02, +0.05] & +0.013 [$-$0.007, +0.038] & +0.01\\
    scored parent: steer fitness up & 0.13 & +0.04 [$-$0.01, +0.09] & $-$0.008 [$-$0.027, +0.014] & $-$0.03\\
    scored parent: steer fitness down & 0.13 & $-$0.02 [$-$0.06, +0.01] & +0.021 [$-$0.010, +0.057] & +0.03\\
    scored parent: random direction & 0.13 & \textbf{+0.05} [+0.01, +0.10] & $-$0.014 [$-$0.032, +0.003] & +0.00\\
    \bottomrule
  \end{tabular}
\end{table}

\section{Controlling the LLM Operator}\label{sec:steering}

A classical operator has parameters, such as a mutation step size, and
there are many methods to adapt them~\cite{10.1162/evco_a_00325}. For the
LLM on the other hand, we can only vary the prompt and the sampling temperature. The closest thing to parameter adaptation is to raise the temperature
when the search stagnates~\cite{liu2023lmea}. 
Both the temperature and the prompt act on the operator
from the outside. We propose to give the
operator a parameter inside the model that we can control and adapt.
This parameter is a direction in the residual stream along which a concept or a search behaviour is represented, and a steering strength which tells the LLM how far to move the state along that direction.

Steering shifts the residual stream at a chosen layer $\ell$. At every
generated token $t$, it adds a scaled direction to the hidden state
$\mathbf{h}_t^{(\ell)}$:
\begin{equation}
  \mathbf{h}_t^{(\ell)} \;\leftarrow\; \mathbf{h}_t^{(\ell)} + c \cdot a \cdot \mathbf{d},
  \label{eq:steer}
\end{equation}
where $\mathbf{d}$ is a unit direction ($\lVert\mathbf{d}\rVert = 1$), $c$ is
the steering strength, and $a>0$ is a scale (the typical activation of an SAE feature,
or the residual norm of the layer). The product $c\cdot a$ is the
length of the step along $\mathbf{d}$, with the strength $c$ as a unitless setting that can be compared across layers and models. The strength plays a role similar to the step size of a mutation, although what it
changes is the code the model writes and this is not directly related to a distance in the search space.

We take directions from two sources, the SAE decoder columns, and contrastive mean differences (difference-of-means steering~\cite{rimsky2024caa}) on a labelled corpus of $4\,712$ algorithms that we got with prompts asking for a concept or for strong exploration or
exploitation (concept present vs.\ absent; most vs.\ least exploratory).
Every single-generation experiment has two controls: A random unit direction at the same norm and a resample with a new seed, which measures how much the output changes by chance.

We ask three questions: Can we write what we can read
(Sec.~\ref{sec:levers})? If we steer for a particular search behaviour instead, does the effect transfer to new problems (Secs.~\ref{sec:dial} and~\ref{sec:transfer})? And finally, is steering beneficial in the AAD loop? (Sec.~\ref{sec:loop})?

\subsection{From concepts to behaviour}\label{sec:levers}
An obvious first candidate is a \emph{lever}: A direction that, added to the state,
makes the model write a given concept (for example a particle swarm algorithm).
Of ten contrastive directions for rare concepts we found, four insert their concept, at the cost of 0.19 to 0.56 more failures (Appendix~\ref{app:steering},
Table~\ref{tab:levers}). Unfortunately, a lever that works does not per se help the search.
In \llamea, a `swarm' lever (an SAE feature) puts a particle swarm in 99\% of the offspring, but selection removes them again and the best \aocc does not
change. A lever can force a heuristic family into the population, but it does not
make the family competitive. We therefore propose to steer the behaviour concepts of the search instead of a particular algorithm family.

\subsection{An exploration dial}\label{sec:dial}
\begin{figure}[t]
  \centering
  \includegraphics[width=0.62\textwidth]{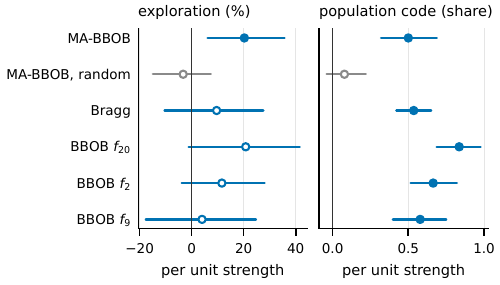}
  \caption{The exploration dial in single generations: Slope per
    unit strength of the measured exploration of the generated code (left)
    and of the share of population-based code (right), initial and
    refine prompts pooled, with 95\% bootstrap intervals; filled marks
    exclude 0. The direction is derived from MA-BBOB code only.
}
  \Description{Two forest plots. Left: The exploration slope is about
    +20 on MA-BBOB (significant), +10 on Bragg and +21, +12 and +4
    on BBOB f20, f2 and f9 (not significant), and about 0 for a random
    direction. Right: The population-code share rises by 0.50 per unit
    strength on MA-BBOB and by 0.54 to 0.84 on all four generalisation
    problems, and stays near 0 for the random direction.}
  \label{fig:dial}
\end{figure}

We take the contrastive `exploration' direction at layer 27, residualised on the concept labels so that it does not simply encode ``write a
population-based algorithm''. In single generations on new MA-BBOB prompts ($1\,152$ offspring algorithms), the measured exploration of the generated algorithms rises by 20 points per unit strength (95\% CI 6 to 36) and their intensification falls. A random direction at the same norm
does not move it ($-3$, CI $-14$ to $8$; Fig.~\ref{fig:dial},
Table~\ref{tab:dial}). The dial is fine-grained but weaker than changing the prompt: Strengths from $-0.4$ to $+0.4$ move the mean exploration from 28\%
to 47\%, while a prompt sentence asking for strong exploitation or exploration moves it from 22\% to 67\% (on a different prompt set, see Table~\ref{tab:dial}).
However, there is also a large effect on the design space: The share of population-based code rises by 0.50 per unit strength (CI 0.31 to 0.70). So it seems that the dial acts first on \emph{outer} exploration (which algorithm
families the AAD method tries) and only through it on \emph{inner} exploration (how widely an algorithm samples the function, which our exploration metric measures). Inside the AAD loop the exploit dial and the
random direction also raise the inner measure (Appendix~\ref{app:loop}).
%We keep the name for the direction it was derived from.

Next we verify how well the proposed dial transfers to another model. On Qwen3-14B, the same
recipe gives +28 points per unit strength
at layer 17 (CI 13 to 44) and +14 at layer 30 (4 to 25), random directions $+1$ and $-12$ (n.s.), and raises the
population-based share by 0.17 and 0.26 (Table~\ref{tab:dial}).

\subsection{Transfer to new problems}\label{sec:transfer}
We applied the MA-BBOB dial unchanged to \llamea prompts
for the three BBOB functions and Bragg (32 initial and 32 refine prompts per strength, up to 64 on Bragg, 384--480 offspring per problem; strengths $\pm0.2$, $\pm0.4$, again with no steering and a random direction as baselines,
Table~\ref{tab:transfer}).

The effect on the design space transfers everywhere. Per unit strength, the share of population-based code rises by 0.54 (Bragg) to 0.84 ($f_{20}$), DE code patterns rise and gradient code falls (Fig.~\ref{fig:dial}, right; Table~\ref{tab:transfer}). The effect on
measured behaviour is weaker and not significant: +21 points per unit strength on $f_{20}$ ($-1$ to
42), +12 on $f_{2}$, +10 on Bragg ($-10$ to 28) and +4 on $f_{9}$. The effect on quality is however problem-dependent. In a single generation, the
explore side writes better code on $f_{2}$ (+0.083 \aocc per unit strength, CI
0.043 to 0.126) and $f_{9}$ (+0.058, CI 0.014 to 0.102), and has no effect on $f_{20}$ and Bragg. On Bragg, it fails less ($-0.30$ per unit strength, CI $-0.45$ to $-0.16$):
The exploit side breaks the code there (84\% failures at $-0.4$, against 56\% unsteered).
%A probe of exploration trained on MA-BBOB code, by
%contrast, barely transfers: On Bragg its readout is only weakly correlated with
%the measured exploration (Spearman 0.20, 197 working algorithms). The
%dial transfers, its readout does not.

%% copied from ../sections/gen (generated by figures/make_appendix.py), restyled for arXiv
\begin{table}[htbp]
  \caption{The MA-BBOB exploration dial applied unchanged to four new problems: Slope per unit strength over strengths $\pm0.2$, $\pm0.4$ and none, with initial and refine prompts pooled (384--480 samples per problem). Bold: 95\% bootstrap CI excludes 0. Exploration and intensification are measured from the traced evaluations. The next four columns are shares of generated code with the concept, and score is the problem's fitness of working code.}
  \label{tab:transfer}
  \small
  \setlength{\tabcolsep}{5pt}
  \begin{tabular}{lrrrrrrrr}
    \toprule
    Problem & expl.\,\% & intens. & population & DE & local search & gradient & score & fail\\
    \midrule
    Bragg & +10 & $-$0.02 & \textbf{+0.54} & \textbf{+0.44} & \textbf{+0.31} & \textbf{$-$0.12} & +0.082 & \textbf{$-$0.30}\\
    BBOB $f_{20}$ & +21 & $-$0.11 & \textbf{+0.84} & \textbf{+0.23} & $-$0.02 & \textbf{$-$0.35} & +0.023 & $-$0.16\\
    BBOB $f_{2}$ & +12 & $-$0.07 & \textbf{+0.66} & \textbf{+0.38} & +0.02 & \textbf{$-$0.41} & \textbf{+0.083} & $-$0.13\\
    BBOB $f_{9}$ & +4 & +0.02 & \textbf{+0.58} & \textbf{+0.23} & $-$0.03 & $-$0.16 & \textbf{+0.058} & +0.09\\
    \bottomrule
  \end{tabular}
\end{table}

\subsection{Steering the AAD loop}\label{sec:loop}
To validate if this one-generation effect survives selection and is useful in the complete AAD loop, we compare eight \llamea configurations: A \emph{control} baseline, the dial at a fixed strength of $+0.3$
(\emph{explore}) or $-0.3$ (\emph{exploit}), \emph{anneal} from $+0.3$
to $-0.3$ over the budget, a \emph{random direction} at the same norm, an
\emph{adaptive dial}, and the obvious alternative to steering, a \emph{prompt} sentence asking for strong exploration or exploitation. The adaptive dial treats the strength as an operator parameter and adapts it with a success rule in the style of the 1/5th rule of evolution strategies~\cite{rechenberg1973}. It leaves
the initial population unsteered and then moves the strength by $-0.1$ after
an offspring that improves the run's best and by $+0.025$ after any other
offspring, clipped to $\pm0.3$, so the strength is stationary at a success rate of 1/5. Unlike the step-size rule, the dial explores while the run stagnates and exploits after progress. Success means improving the run's best, which is what elitist selection in \llamea rewards.

\begin{figure}[t]
  \centering
  \includegraphics[width=0.62\textwidth]{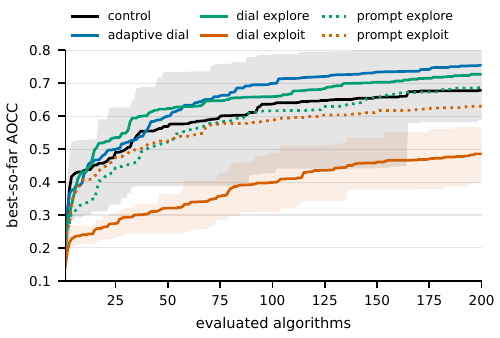}
  \caption{Best-so-far \aocc of steered \llamea on MA-BBOB, mean over 16
    seeds (bands: Interquartile range of control and the exploit dial).}
  \Description{Line chart over 200 evaluations. The adaptive dial ends
    highest at 0.75, the explore dial at 0.73, control at 0.68, the
    prompts at 0.63 to 0.69, and the exploit dial far below at 0.49.}
    
  \label{fig:budget200}
\end{figure}

\paragraph{Exploiting hurts.}
Table~\ref{tab:mabbob} and Fig.~\ref{fig:budget200} show the results on MA-BBOB after 200 evaluations, 16 seeds per configuration. Steering towards
exploitation is harmful: $-0.19$ \aocc (CI $-0.30$ to $-0.07$),
and explore beats exploit by +0.24 (CI +0.16 to +0.32, 14 of 16 seeds).
The exploit side narrows the search, measured by the number of
algorithm families per run (Sec.~\ref{sec:setup}), which here means outer
exploration. The exploit dial
writes 21.6 families per run against 36.2 for control ($-14.6$, CI
$-22.4$ to $-8.1$). Note that the concepts are matched by
patterns on the code, so it misses concepts written in unusual ways and does not weigh how different two families are. 
%It also grows with the
%number of algorithms, which is why we compare configurations at the same budget.

%% copied from ../sections/gen (generated by figures/make_appendix.py), restyled for arXiv
\begin{table}[htbp]
  \caption{Steered \llamea on MA-BBOB after 200 evaluated algorithms, mean over 16 seeds: Best \aocc and number of algorithm families written per run, with the paired difference to control and its 95\% bootstrap CI. Bold: CI excludes 0.}
  \label{tab:mabbob}
  \small
  \setlength{\tabcolsep}{5pt}
  \begin{tabular}{lrlrl}
    \toprule
    Configuration & best & $\Delta$ [95\% CI] & families & $\Delta$ [95\% CI]\\
    \midrule
    control & 0.68 & -- & 36.2 & --\\
    adaptive dial & 0.75 & \textbf{+0.08} [+0.02, +0.13] & 47.1 & \textbf{+10.9} [+3.4, +18.1]\\
    dial explore & 0.73 & +0.05 [$-$0.04, +0.13] & 38.2 & +2.0 [$-$4.9, +8.7]\\
    dial exploit & 0.49 & \textbf{$-$0.19} [$-$0.30, $-$0.07] & 21.6 & \textbf{$-$14.6} [$-$22.4, $-$8.1]\\
    dial anneal & 0.70 & +0.02 [$-$0.07, +0.11] & 38.2 & +2.0 [$-$6.1, +9.9]\\
    random dir. & 0.66 & $-$0.02 [$-$0.11, +0.07] & 39.1 & +2.9 [$-$4.8, +8.9]\\
    prompt explore & 0.69 & +0.01 [$-$0.07, +0.08] & 21.0 & \textbf{$-$15.2} [$-$21.6, $-$9.1]\\
    prompt exploit & 0.63 & $-$0.05 [$-$0.12, +0.03] & 24.8 & \textbf{$-$11.4} [$-$18.4, $-$5.1]\\
    \bottomrule
  \end{tabular}
\end{table}

\paragraph{An adaptive dial helps.}
The adaptive dial is the best of these configurations and the only one that widens the search (+10.9 families, CI 3.4 to 18.1), at a cost of 6\% more failures. Its gain over control is significant with +0.08 (+0.02 to +0.13, winning 12 of
16 seeds). Because improvements are rare (about 5\% of offspring), the rule actually saturates and is more like an ``explore after an
unsteered start'' (mean strength +0.25). We also tried a version calibrated to the actual
success rate, but it is not better ($-0.05$, CI $-0.13$ to $+0.03$, 8 seeds).
All configurations still improve from 100 to 200 evaluations (Table~\ref{tab:mabbob-b200}).

With Holm's correction over the configuration-versus-control tests on MA-BBOB (Table~\ref{tab:multiplicity}), the harm of the exploit dial survives (Holm $p=0.049$), but the gain of the adaptive dial does not ($p=0.021$, Holm 0.13). Over all 32 comparisons on all
problems, neither survives.
We therefore did another experiment with 24 new runs, with our hypothesis, test and seeds committed to the repository beforehand, and two new baselines: The prompt sentence driven by the same schedule, and a constant higher sampling temperature (1.1 instead of 0.8, from the start).

%\paragraph{Confirmation.}
On the 24 new runs, the adaptive dial again beats control at 200 evaluations (Table~\ref{tab:confirm}; winning on 17 of 24 seeds), also for the best algorithms
re-evaluated on $100$ held-out MA-BBOB instances. The prompt and temperature
baselines cannot be distinguished from it though (Holm-corrected $p=0.83$). A second
confirmation run shows that adapting the strength is not what matters: A fixed
+0.25 after an unsteered start also beats control (+0.065, CI +0.005 to +0.126,
$p=0.026$) and differs little from the adaptive rule (+0.011, CI $-0.040$ to
$+0.061$). So what is confirmed is that more variation helps, after an unsteered start for the dial and steering is one of three ways to apply it, next to
the prompt and the temperature. 
%The point estimates favour it
%(+0.029 over the prompt, +0.014 over the temperature, both n.s.). 

%\paragraph{Steering versus prompting.}
%Apart from the adaptive dial, no configuration differs significantly from control ($|\Delta|\le0.05$ at 200). 
The prompts move the measured exploration
more than the dial (+19 against +8 points), but they cut 11
to 15 families (Table~\ref{tab:mabbob}) and leave a lexical imprint. For example, under the exploit prompt, 84\%
of the algorithms use step-size adaptation (control 35\%;
Table~\ref{tab:mabbob-concepts}).

The means differ in what the AAD loop explores: The dial and the temperature widen the search (44 and 48 families per run, control 35), but the prompt schedule does not (32).

Combining the dial with a temperature of 1.1 (also run afterwards) beats control too (+0.059, CI +0.009 to +0.110, $p=0.018$), but not either component (Holm
$p=1.0$; interaction $-0.077$, CI $-0.162$ to $+0.012$), and fails most often (22.4\%) while writing the most families (53 per run). In other words, beyond a point, more variation buys breadth, but not better algorithms.

\begin{table}[htbp]
  \caption{Confirmation runs on MA-BBOB, 24 new seeds, 200
    evaluations: Best \aocc (mean), paired difference to control with its
    95\% bootstrap CI, failure rate of the generated algorithms, and the
    paired difference of each run's best algorithm on 100 held-out
    instances (bold: CI excludes 0). Primary
    test (adaptive $>$ control, one-sided paired $t$-test): $p=0.005$; \\
    %no secondary comparison survives Holm's correction. 
    \small{$^\ast$Run afterwards with its own plan.} 
    }
  \label{tab:confirm}
  \small
  \setlength{\tabcolsep}{5pt}
  \setlength{\tabcolsep}{5pt}
  \begin{tabular}{lrrrr}
    \toprule
    Configuration & best & $\Delta$ [95\% CI] & fail. & held-out $\Delta$\\
    \midrule
    control & 0.664 & -- & 14.2\% & --\\
    adaptive dial & 0.739 & \textbf{+0.075} [+0.023, +0.127] & 19.8\% & \textbf{+0.093}\\
    adaptive prompt & 0.711 & +0.047 [$-$0.011, +0.108] & 14.8\% & +0.049\\
    temperature 1.1 & 0.725 & +0.061 [$-$0.011, +0.133] & 17.9\% & \textbf{+0.081}\\
    fixed dial +0.25$^\ast$ & 0.729 & \textbf{+0.065} [+0.005, +0.126] & 15.9\% & \textbf{+0.086}\\
    dial + temp.\ 1.1$^\ast$ & 0.723 & +0.059 [+0.009, +0.110] & 22.4\% & \textbf{+0.088}\\
    \bottomrule
  \end{tabular}
\end{table}

\paragraph{Generalisation to BBOB 20-D}
To see whether the loop results generalise to landscapes of a different kind, we ran six configurations (control, adaptive dial, dial explore and exploit, prompt explore and exploit) with 10 runs, 100 evaluations each, on three different BBOB functions (Table~\ref{tab:bbob}, Fig.~\ref{fig:curves-transfer}). 
%The parameter-control intuition that exploit on unimodal and explore on multimodal functions works well, does not carry over to the design space of AAD.
On the multimodal $f_{20}$, all configurations end within $\pm0.05$ of control (equivalence bound), `explore' has the best anytime curve (+0.025, CI 0.004 to 0.057). On the unimodal $f_{2}$, exploit ends below control
($-0.21$, CI $-0.40$ to $0.01$) and the other configurations are close to control. On $f_{9}$, all are within $\pm0.02$ of control, and explore is again the best (+0.013, CI 0.007 to 0.020, winning 10 of 10 seeds, Holm-significant within the problem). The final algorithms
keep their score on held-out instances (gap $\le0.021$, no failures).

We see a similar AAD behaviour using the exploit/explore dial on these 3 problems. The exploit dial cuts the families written by 9 to 13 on every function (all
significant) and nearly removes DE and crossover entirely
(Table~\ref{tab:bbob-full}). 87\% of the best
algorithms on $f_2$ use DE, and
exploit-steered runs rarely find them. 
%On $f_{20}$,
%exploit lowers the measured exploration of the generated code by 21 points, but not the best fitness.

%\paragraph{Beyond benchmark functions: Bragg.}
On the photonics problem, steering in the loop does not help (using 12 seeds, 100 evaluations; Table~\ref{tab:bragg}). Every steered configuration ends below control (control 0.765; adaptive $-0.09$, CI $-0.19$ to $0.00$; explore $-0.06$, exploit $-0.07$; none significant after Holm's correction). As on BBOB, the
exploit dial narrows the design space. It writes 7 fewer families (CI 2 to 13), uses DE in 24\% of its algorithms (control 61\%) and fails more
often (+14 points). 
%Steering the initial population does not break it: 44\% of the initial algorithms fail at $+0.3$ and 62\% at $-0.3$,
%against 58\% for control.

\begin{table}[htbp]
  \caption{BBOB 20-D, best \aocc of the run (training instances 10--14)
    and of its best algorithm on held-out instances 15--30, mean over
    10 seeds. Bold: Best configuration (ties both bold).}
  \label{tab:bbob}
  \small
  \setlength{\tabcolsep}{5pt}
  \begin{tabular}{lrrrrrr}
    \toprule
    & \multicolumn{2}{c}{$f_{20}$ (multimodal)} & \multicolumn{2}{c}{$f_2$
    (ellipsoid)} & \multicolumn{2}{c}{$f_9$ (Rosenbrock)}\\
    \cmidrule(lr){2-3}\cmidrule(lr){4-5}\cmidrule(lr){6-7}
    Configuration & train & test & train & test & train & test\\
    \midrule
    control & 0.240 & 0.236 & 0.593 & \textbf{0.578} & 0.333 & 0.328\\
    adaptive dial & \textbf{0.259} & \textbf{0.257} & \textbf{0.598} &
      0.577 & 0.331 & 0.327\\
    dial explore & 0.258 & 0.252 & 0.537 & 0.541 & \textbf{0.347} &
      \textbf{0.336}\\
    dial exploit & 0.255 & 0.247 & 0.381 & 0.381 & 0.337 & 0.331\\
    prompt explore & 0.254 & 0.251 & 0.352 & 0.344 & 0.333 & 0.327\\
    prompt exploit & \textbf{0.259} & 0.252 & 0.359 & 0.356 & 0.340 & 0.333\\
    \bottomrule
  \end{tabular}
\end{table}

\section{Discussion, Limitations and Conclusion}\label{sec:discussion}

Mechanistic interpretability opens the black-box LLM variation operator in AAD frameworks, offering both diagnostic insight and internal search control.

\paragraph{Key Insights and Implications.}
First, internal activations reveal early during code generation whether an offspring will crash (and often the type of error) outperforming code text, static linters, or a second model reading the finished code. While the ranking of the probe transfers across problems without retraining (requiring only a problem-specific threshold), a simple smoke test dominates it on fast benchmarks like MA-BBOB; pre-screening via internal states is therefore best reserved for expensive, non-truncatable evaluations such as physical simulations or model training.

Second, the LLM listens selectively to its prompt. For a single parent, it acts on the parent code and error trace while ignoring the scalar fitness score, meaning single-parent prompts can omit scores without loss. When multiple parents are provided (e.g., for crossover), scores influence the output both numerically and, more strongly, through the ordering they impose. Reversing order and scores costs $0.05$ \aocc, double the effect of reversing scores alone. Whether scores affect behaviour across multiple generations remains open.

Third, activation steering provides a continuous, third control channel alongside prompt wording and sampling temperature. Unlike prompting, it leaves the prompt unchanged, avoiding lexical imprinting on generated code. It also transfers across models and unseen problems. In a single generation, our exploration dial shifts outer exploration (the algorithm families generated) rather than inner search behaviour. Inside the evolutionary loop, selection retains competitive families, so performance depends on preserving the right family for the landscape. Steering toward exploitation narrows diversity and removes necessary families (such as DE on $f_2$), hurting performance, whereas steering toward exploration after an unsteered start improves MA-BBOB and yields a small gain on $f_9$, while matching control on $f_{20}$ and $f_2$ and underperforming on Bragg. Because optimal steering strength is problem-dependent, future work should adapt it online (for example via multi-armed bandits or Bayesian optimisation over strength, layer, and schedule) and determine when steering outperforms or complements prompt and temperature schedules.

\paragraph{Limitations.}
Our design-space analysis relies on code-pattern matching, which misses unconventional implementations. Validated against an LLM judge (Qwen3-14B, 240 algorithms), patterns agree strongly on our core claims (population, DE, crossover, covariance: Cohen's $\kappa$ 0.88--0.96; gradient: 0.79), are conservative for loosely defined concepts (elitism, local search, adaptive parameters: precision $\ge 0.92$, recall $\le 0.27$), and over-detect particle swarms (precision 0.31). Family counts thus reflect measured design-space diversity. Additionally, behavioural exploration is defined only for working offspring, and detecting crashes with probing is strongest on finished code. Finally, our experiments cover open-weight models of 8B--14B parameters (with loop runs on Qwen3-8B only), because mechanistic methods require weight access, extending these insights to closed frontier models and other AAD frameworks remains an open challenge.

Ultimately, \emph{mechanistic interpretability} offers a new way to understand and control LLM-driven evolutionary operators.

\subsection*{Use of Generative AI}
Claude (Anthropic) assisted with implementing
boilerplate and analysis code, and polishing text. The authors directed the research, reviewed everything, and take full responsibility for the content of this paper.

\bibliographystyle{unsrtnat}
\bibliography{arxiv/refs}

%% Appendix. For the GECCO submission this part goes into the
%% (anonymised) supplementary material; it is compiled after the
%% references so the main paper stays within 8 pages.
\clearpage
\appendix
% number appendix tables and figures by section (Table A.1, Figure C.2)
\counterwithin{table}{section}
\counterwithin{figure}{section}

\section{Overview of the Experiments}\label{app:experiments}

Table~\ref{tab:campaigns} summarizes all experiments conducted in this study and links each campaign to its corresponding section.

\begin{table}[htbp]
  \caption{Overview of the experiments (Qwen3-8B unless noted) and the
    number of algorithms generated. Runs are full \llamea runs (100
    algorithms each unless noted). Single-generation experiments sample
    one offspring per prompt and steering strength. $^\ast$Plus 8 runs of a
    calibrated variant of the adaptive dial.}
  \label{tab:campaigns}
  \small
  \setlength{\tabcolsep}{5pt}
  \begin{tabular}{llrr}
    \toprule
    Campaign & Purpose & Runs & Algorithms\\
    \midrule
    probing & probes, Sec.~\ref{sec:reading} & 12 & 1,200\\
    replication & Qwen3-14B, Gemma & 2 $\times$ 24 & 4,800\\
    pre-screen, MA-BBOB & non-inferiority test & 36 $\times$ 2 & 7,200\\
    pre-screen, Bragg & in the loop & 12 $\times$ 2 & 2,400\\
    counterfactuals & Sec.~\ref{sec:listening} & -- & 4,180\\
    ranked parents & Sec.~\ref{sec:listening} & -- & 576\\
    corpus & contrastive directions & -- & 4,712\\
    dial & single generations & -- & 1,152\\
    dial, Qwen3-14B & single generations & -- & 1,147\\
    dial, generalisation & single generations & -- & 1,632\\
    \llamea, MA-BBOB & 8 configurations, 16 seeds, & 136 & 27,200\\
      & 200 evaluations$^\ast$ & & \\
    \llamea, confirmation & 6 configurations, 24 seeds, & 144 & 28,800\\
      & 200 evaluations & & \\
    \llamea, BBOB 20-D & 6 configurations, 10 seeds & 3 $\times$ 60 & 18,000\\
    \llamea, Bragg & 4 configurations, 12 seeds & 48 & 4,800\\
    \bottomrule
  \end{tabular}
\end{table}

\FloatBarrier
\section{Reading the Generator: Details}\label{app:reading}

\begin{figure}[t]
  \centering
  \includegraphics[width=\textwidth]{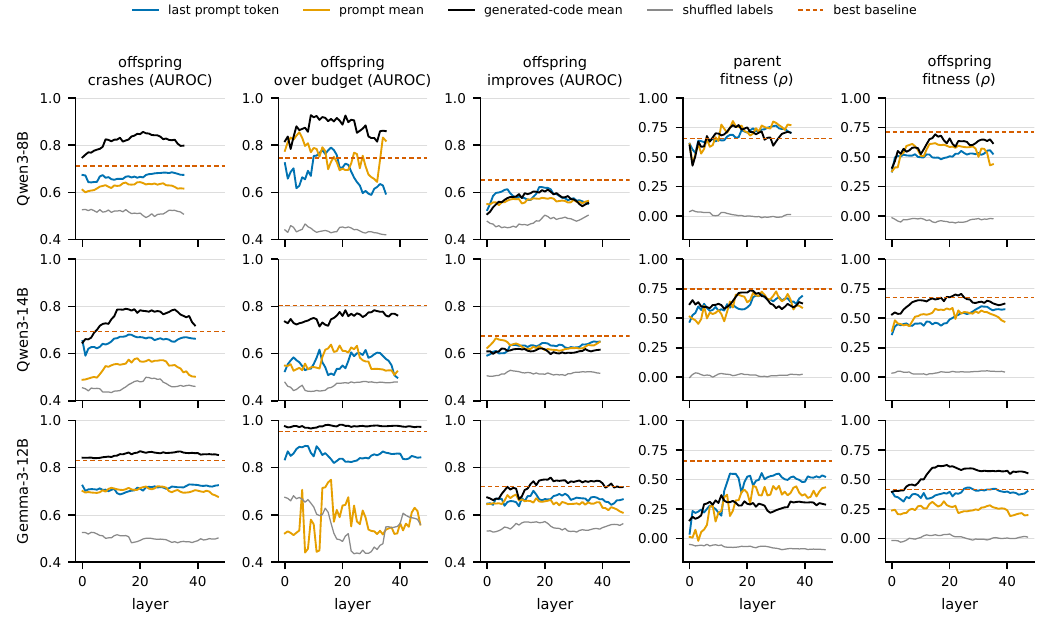}
  \caption{Probe scores per layer for all targets (columns) and models
    (rows), at three positions: Last prompt token, mean over the prompt,
    and mean over the generated code. Grey: The generated-code probe on
    shuffled labels. Dashed: The best single baseline (metadata, code
    text or output uncertainty).}
  \Description{A grid of 15 line plots. The generated-code probe is
    highest for crashes and over-budget offspring in all three models.
    No probe exceeds the baseline for offspring improvement.}
  \label{fig:probes-all}
\end{figure}

Figure~\ref{fig:probes-all} shows the probe scores across all targets, models, layers, and token positions. Probes for offspring outcomes read the generated code, whereas probes for parent fitness read the prompt. Three patterns hold across all models. First, offspring fitness is much more decodable from the generated code (black) than from the prompt (blue, orange). Failure is therefore a property of the generated code rather than the prompt. Second, parent fitness is decodable from the prompt at every position, which is expected because the prompt contains the parent and its score. Third, whether an offspring improves upon its parent is barely decodable, and the probe adds no value over metadata and text baselines. Nothing in the hidden state directly predicts progress.

Table~\ref{tab:incremental} details the incremental value of the probes over the baselines. For crashes, the probe improves upon metadata and text in all three models. For over-budget offspring, it adds value only in Qwen3-8B, because parent outcomes already predict most budget overruns. For offspring fitness, it helps only in Gemma-3-12B, where text baselines are weak.

Because a static linter is a natural baseline for detecting crashes, we ran \texttt{pyflakes} on the 1,200 Qwen3-8B offspring. It flags fatal errors—such as undefined names, undefined locals, or syntax errors—in 1.2\% of the offspring. While all flagged offspring crash, they represent only 7\% of total crashes; most failures are runtime value, type, and index errors. Out of 14 \texttt{NameError} crashes, the linter catches 10. Alone, linter message counts reach an AUROC of 0.52 and add +0.007 (CI $-0.007$ to $+0.024$) to the metadata and text baselines. In contrast, the probe adds +0.08 (CI 0.05 to 0.11) on top of metadata, text, and linter features. It also separates the 195 crashes missed by the linter from working offspring with an AUROC of 0.85.

%% copied from ../sections/gen (generated by figures/make_appendix.py), restyled for arXiv
\begin{table}[htbp]
  \caption{Incremental value of the code-state probe (P, the mean over the generated code with the best layer chosen inside the folds) over search metadata (M) and code text with output uncertainty (T). Scores are AUROC or Spearman $\rho$ under nested leave-one-run-out. $\Delta$ is M+T+P $-$ M+T with a 95\% bootstrap CI.}
  \label{tab:incremental}
  \small
  \setlength{\tabcolsep}{5pt}
  \begin{tabular}{llrrrrl}
    \toprule
    Model & Target & M & M+T & P & M+T+P & $\Delta$ [95\% CI]\\
    \midrule
    Qwen3-8B & crash & 0.64 & 0.77 & 0.85 & 0.85 & \textbf{+0.08} [+0.05, +0.11]\\
     & over budget & 0.91 & 0.93 & 0.94 & 0.96 & \textbf{+0.03} [+0.01, +0.08]\\
     & improves & 0.66 & 0.68 & 0.61 & 0.68 & $-$0.00 [$-$0.01, +0.01]\\
     & fitness ($\rho$) & 0.77 & 0.80 & 0.68 & 0.81 & +0.01 [$-$0.01, +0.03]\\
    \midrule
    Qwen3-14B & crash & 0.60 & 0.70 & 0.76 & 0.76 & \textbf{+0.06} [+0.03, +0.09]\\
     & over budget & 0.85 & 0.90 & 0.84 & 0.91 & +0.01 [$-$0.01, +0.03]\\
     & improves & 0.67 & 0.69 & 0.62 & 0.69 & $-$0.00 [$-$0.01, +0.01]\\
     & fitness ($\rho$) & 0.71 & 0.76 & 0.68 & 0.78 & +0.01 [$-$0.02, +0.04]\\
    \midrule
    Gemma-3-12B & crash & 0.72 & 0.84 & 0.86 & 0.86 & \textbf{+0.02} [+0.01, +0.03]\\
     & over budget & 0.80 & 0.85 & 0.96 & 0.85 & $-$0.00 [$-$0.07, +0.05]\\
     & improves & 0.74 & 0.77 & 0.69 & 0.76 & $-$0.01 [$-$0.02, +0.01]\\
     & fitness ($\rho$) & 0.43 & 0.53 & 0.61 & 0.62 & \textbf{+0.09} [+0.06, +0.12]\\
    \bottomrule
  \end{tabular}
\end{table}

\paragraph{Pre-screen.}
Table~\ref{tab:prescreen-rules} compares threshold rules offline on the confirmation test runs that lacked a pre-screen. All rules flag roughly a quarter of the offspring and catch about 70\% of the failures. However, they also discard 15--17\% of working offspring and 11--14\% of the top decile. Because calibrated rules offered no advantage over a fixed threshold, we retained the simplest rule.

Table~\ref{tab:smoke} compares our pre-screen against smoke tests on the same offspring. Running an offspring on a single instance for 100 function evaluations catches 85\% of failures while losing almost no working algorithms. Most of the smoke test overhead comes from sandbox startup (about 2.6\,s of the 2.7\,s total). Running the smoke test inside the full evaluation sandbox would therefore add negligible cost.

Table~\ref{tab:prescreen-transfer} shows how the frozen probe transfers to single generations on Bragg (Sec.~\ref{sec:transfer}). Because 59\% of Bragg offspring fail, the MA-BBOB threshold flags every candidate. Nevertheless, ranking by the frozen probe score remains effective. Filtering out the top 21\% achieves 85\% precision (against a 59\% base rate), and the probe's AUROC of 0.70 nearly matches a probe trained directly on Bragg (0.72).

%% copied from ../sections/gen (generated by figures/make_appendix.py), restyled for arXiv
\begin{table}[htbp]
  \caption{Threshold rules for the pre-screen, applied offline to the 3,600 offspring of the 36 runs without the pre-screen, in which every offspring was evaluated (failure rate 16.5\%). Caught is the share of the failures that a rule flags. Lost is the share of the working offspring, and of the top decile, that it would skip.}
  \label{tab:prescreen-rules}
  \small
  \setlength{\tabcolsep}{5pt}
  \begin{tabular}{lrrrrr}
    \toprule
    Rule & flagged & caught & working lost & top 10\% lost & precision\\
    \midrule
    fixed threshold & 25\% & 71\% & 16\% & 11\% & 46\%\\
    per operator & 25\% & 65\% & 17\% & 14\% & 43\%\\
    calibrated risk & 25\% & 71\% & 16\% & 11\% & 47\%\\
    running quantile & 24\% & 70\% & 15\% & 11\% & 47\%\\
    \bottomrule
  \end{tabular}
\end{table}

%% copied from ../sections/gen (generated by figures/make_appendix.py), restyled for arXiv
\begin{table}[htbp]
  \caption{The probe pre-screen compared with smoke tests on the 3,600 offspring of the 36 runs without the pre-screen (16.5\% fail), each re-evaluated in the original sandbox. Flagged offspring are not evaluated in full. Cost is the time spent on the screen as a share of the time of all full evaluations.}
  \label{tab:smoke}
  \small
  \setlength{\tabcolsep}{5pt}
  \begin{tabular}{lrrrrr}
    \toprule
    Screen & flagged & caught & working lost & precision & cost\\
    \midrule
    probe, fixed threshold & 25\% & 71\% & 16\% & 46\% & 0\%\\
    smoke test: 1 instance, 100 evals & 14\% & 85\% & 0\% & 100\% & 55\%\\
    smoke test: 1 instance, full budget & 16\% & 97\% & 0\% & 100\% & 62\%\\
    probe, then smoke test (100) & 29\% & 91\% & 16\% & 52\% & 41\%\\
    oracle & 16\% & 100\% & 0\% & 100\% & 0\%\\
    \bottomrule
  \end{tabular}
\end{table}

%% copied from ../sections/gen (generated by figures/make_appendix.py), restyled for arXiv
\begin{table}[htbp]
  \caption{The frozen MA-BBOB failure probe on single generations for Bragg, without retraining, with the MA-BBOB corpus as reference. Refit is a probe trained and cross-validated on the problem itself, and length the AUROC of code length. Skipped is the share that the MA-BBOB threshold skips, and prec.@21\% the precision when the top 21\% by frozen score are skipped.}
  \label{tab:prescreen-transfer}
  \small
  \setlength{\tabcolsep}{5pt}
  \begin{tabular}{lrrlrrrr}
    \toprule
    Problem & $n$ & fail & frozen AUROC & refit & length & skipped & prec.@21\%\\
    \midrule
    Bragg & 480 & 59\% & 0.70 (0.65--0.74) & 0.72 & 0.46 & 100\% & 85\%\\
    MA-BBOB corpus (reference) & 4712 & 19\% & 0.82 (0.81--0.84) & 0.88 & -- & 52\% & 53\%\\
    \bottomrule
  \end{tabular}
\end{table}

\paragraph{Counterfactual prompts.}
Table~\ref{tab:counterfactual} lists all counterfactual prompt variants. Only modifying the error trace of a crashed parent changes the outcome; altering the score, feedback, or budget message has no effect. Steering along the parent-fitness probe direction changes how closely the offspring resembles its parent. Steering toward a high-fitness parent reduces similarity ($-0.03$), whereas steering toward a low-fitness parent increases it ($+0.03$), without affecting failure rates or fitness. Applying a random direction of the same norm increases failures, showing that any dense token-level perturbation carries a cost.

For variants without a significant effect, two one-sided tests bound the impact. Across runs, 90\% bootstrap CIs rule out fitness changes larger than 0.020 (deleted feedback), 0.015 (score set to 0.01), 0.031 (score set to 0.90), and 0.034 (budget message) \aocc, as well as failure-rate shifts larger than 0.04 to 0.07. Setting the score to 0.01 is the only working-parent modification that alters the generated code: the offspring becomes slightly less similar to its parent ($-0.016$, 95\% CI $-0.026$ to $-0.007$) and retains the parent's name less frequently ($-0.03$).

\paragraph{Ranked parents.}
From each probing run, we sampled three sets of four working parents with distinct scores (a spread of at least 0.15 \aocc{} and adjacent scores separated by at least 0.02; 36 sets total, averaging $0.49$ for the best parent and $0.21$ for the worst). Following standard \llamea{} recombination, the prompt presents all four parents with their descriptions, code, and scores, and asks the model to combine their strengths. We tested four variants: true scores ordered best-first; reversed scores ordered by the reversed score; reversed scores in the original order; and no scores in the original order. Each variant generated four offspring using common random numbers. We define \emph{tilt} as code similarity to the truly best parent minus similarity to the truly worst parent. Compared to the true ranking ($0.32$), tilt drops by $0.15$ (95\% CI $0.11$ to $0.20$) with reversed ranking, by $0.05$ ($0.02$ to $0.09$) with reversed scores alone, and by $0.04$ ($0.02$ to $0.06$) without scores. Offspring most closely resemble the truly best parent in 55\% of cases under the true ranking, dropping to 44--45\% otherwise. Failure rates rise from 10\% to 15--19\% across all three altered variants, though their CIs include zero. Working offspring fitness drops by $0.053$ ($0.026$ to $0.086$), $0.025$ ($0.004$ to $0.047$), and $0.010$ ($-0.008$ to $0.028$) \aocc{}, respectively. The share of offspring outperforming the best parent (12\%) does not change significantly.

Table~\ref{tab:cf-models} repeats the main counterfactual variants on Qwen3-14B and Gemma-3-12B. None of the models rely on the numerical score. While the error trace matters for both Qwen models, Gemma exhibits a high failure rate regardless of the prompt (72\% after a crashed parent), and providing the error trace does not reduce it.

%% copied from ../sections/gen (generated by figures/make_appendix.py), restyled for arXiv
\begin{table}[htbp]
  \caption{Counterfactual prompts in three models: Change in the offspring's failure rate, with 95\% bootstrap CI (bold: Excludes 0). The upper rows are crashed parents, the lower rows working parents. Failure rates with the unchanged prompt (crashed/working parent): Qwen3-8B 0.43/0.12, Qwen3-14B 0.52/0.12, Gemma-3-12B 0.72/0.36.}
  \label{tab:cf-models}
  \small
  \setlength{\tabcolsep}{5pt}
  \begin{tabular}{llll}
    \toprule
    Variant & Qwen3-8B & Qwen3-14B & Gemma-3-12B\\
    \midrule
    trace deleted & \textbf{+0.22} [+0.14, +0.33] & \textbf{+0.24} [+0.11, +0.37] & +0.01 [$-$0.08, +0.12]\\
    generic error & \textbf{+0.16} [+0.09, +0.25] & \textbf{+0.18} [+0.06, +0.31] & +0.02 [$-$0.04, +0.09]\\
    feedback deleted & +0.02 [$-$0.04, +0.07] & $-$0.01 [$-$0.05, +0.03] & +0.01 [$-$0.05, +0.09]\\
    score 0.01 & +0.01 [$-$0.02, +0.05] & $-$0.03 [$-$0.07, +0.02] & \textbf{+0.08} [+0.01, +0.14]\\
    score 0.90 & +0.02 [$-$0.03, +0.08] & $-$0.00 [$-$0.05, +0.04] & +0.04 [$-$0.02, +0.10]\\
    \bottomrule
  \end{tabular}
\end{table}

\paragraph{Attribution graphs.}
Table~\ref{tab:attribution} reports the share of influence per prompt span in Qwen3-8B attribution graphs. At the exact token where a fix diverges from a crashed parent, influence from the error trace rises and influence from the parent code falls, relative to a copied token in the same response. This effect is driven by edits on the specific line cited in the error. For working parents, edits occur early in the code, meaning the comparison copied token is usually an import statement. Because such tokens differ in both position and role, we draw no conclusions from working parents. The mean replacement score is only 0.11; most influence flows through transcoder error nodes, meaning these shares show where influence originates in the prompt rather than which internal features mediate it.

%% copied from ../sections/gen (generated by figures/make_appendix.py), restyled for arXiv
\begin{table}[htbp]
  \caption{Attribution graphs of Qwen3-8B (circuit tracer with transcoders). Top: Mean share of the influence on the target token per prompt span. The target is the first token where the offspring departs from its parent (edit) or a token of the same response that copies the parent (copy), for crashed and for working parents. Bottom: Paired difference edit $-$ copy of the error-trace and parent-code shares for crashed parents, with 95\% bootstrap CI, change relative to the copy token and one-sample $t$-test. Mean replacement score: 0.11.}
  \label{tab:attribution}
  \small
  \setlength{\tabcolsep}{5pt}
  \begin{tabular}{lllll}
    \toprule
    Span & crashed: edit & crashed: copy & working: edit & working: copy\\
    \midrule
    response written so far & 0.635 & 0.523 & 0.527 & 0.453\\
    parent code & 0.174 & 0.273 & 0.233 & 0.241\\
    task description & 0.064 & 0.076 & 0.089 & 0.119\\
    population & 0.029 & 0.026 & 0.056 & 0.037\\
    feedback / error trace & 0.023 & 0.016 & 0.005 & 0.005\\
    \midrule
    \multicolumn{5}{l}{\emph{Crashed parents, paired edit $-$ copy}}\\
    all pairs ($n=22$) & \multicolumn{4}{l}{error: \textbf{+0.007} [+0.003, +0.011] (+42\%, $p=0.0014$)}\\
     & \multicolumn{4}{l}{parent code: \textbf{$-$0.104} [$-$0.142, $-$0.066] ($-$37\%, $p<0.0001$)}\\
    edit on the error line ($n=16$) & \multicolumn{4}{l}{error: \textbf{+0.010} [+0.006, +0.014] (+61\%, $p=0.0003$)}\\
     & \multicolumn{4}{l}{parent code: \textbf{$-$0.110} [$-$0.162, $-$0.057] ($-$38\%, $p=0.0013$)}\\
    \bottomrule
  \end{tabular}
\end{table}

\begin{figure}[t]
  \centering
  \includegraphics[width=0.9\textwidth]{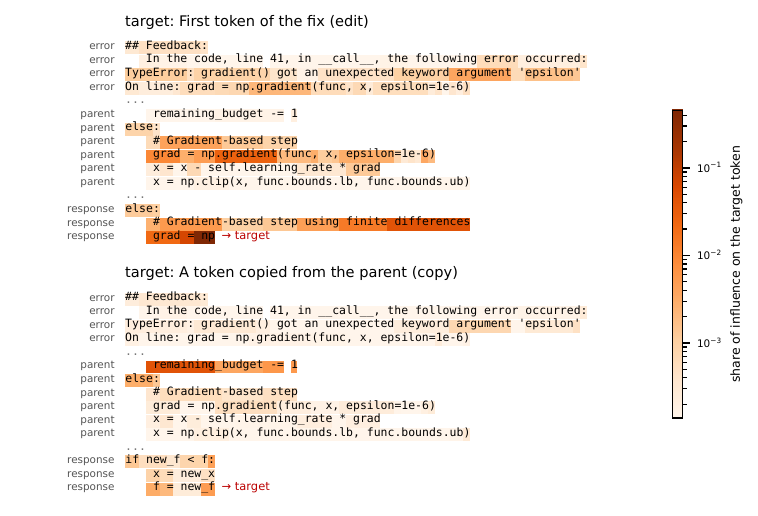}
  \caption{Share of the influence on the target token per prompt token,
    from attribution graphs of Qwen3-8B, for a crashed parent whose error
    is \texttt{TypeError: gradient() got an unexpected keyword argument
    `epsilon'}. Top: The target is the first token of the fix
    (\texttt{.zeros} after \texttt{grad = np}). Bottom: The target is a
    token of the same response that copies the parent (\texttt{remaining},
    from the parent line \texttt{remaining\_budget -= 1}). Shown are the
    error message, the lines of the parent around the failing line, and
    the end of the response.}
  \Description{Two panels of code text with each token shaded by its
    influence. In the top panel the error message words 'argument' and
    '.gradient' and the failing line of the parent are dark. In the bottom
    panel they are pale and the parent line 'remaining\_budget -= 1' is
    dark.}
  \label{fig:attribution-heatmap}
\end{figure}

Figure~\ref{fig:attribution-heatmap} illustrates this token-by-token attribution on a single example. Here, the parent called \texttt{np.gradient} with an invalid argument, and the offspring replaces it with finite differences. At the first token of the fix, influence comes primarily from the error message and the failing parent line. At a copied token, influence shifts to the corresponding parent line being copied. In both cases, the already-generated response accounts for the largest share of influence (69\% and 42\%). Because this example exhibits the strongest effect among the 22 crashed parents, it illustrates the mechanism rather than its typical magnitude. The anonymised repository includes this graph and seven others in Anthropic's interactive attribution-graph viewer (under \texttt{exp02\_feedback\_attribution/graph\_viewer}).

\FloatBarrier
\section{Algorithmic Concepts}\label{app:concepts}

Table~\ref{tab:concepts} lists the 18 algorithmic concepts alongside the code patterns used to detect them. These concepts define the algorithm families analyzed in Sec.~\ref{sec:setup}.

%% copied from ../sections/gen (generated by figures/make_appendix.py), restyled for arXiv
\begin{table}[htbp]
  \caption{The 18 algorithmic concepts and the code patterns that detect them. The patterns are case-sensitive regular expressions on the code with comments and string literals removed. Most match anywhere in an identifier, so \texttt{restart} also matches \texttt{n\_restarts}. A * marks a word prefix. The set of concepts found in an algorithm is its family.}
  \label{tab:concepts}
  \small
  \setlength{\tabcolsep}{5pt}
  \begin{tabular}{l>{\raggedright\arraybackslash}p{0.62\columnwidth}}
    \toprule
    Concept & Detected by\\
    \midrule
    population & \texttt{pop}, \texttt{pop\_size}, \texttt{population}*, \texttt{swarm}*\\
    differential evolution (DE) & \texttt{mutant}*, \texttt{differential}, or a difference-vector mutation \texttt{F*(x\_b - x\_c)}\\
    crossover & \texttt{crossover}, \texttt{recombin}*, \texttt{CR}\\
    particle swarm & \texttt{velocit}*, \texttt{inertia}, \texttt{pbest}, \texttt{gbest}, \texttt{personal\_best}, \texttt{social}, \texttt{cognitive}\\
    CMA-style covariance & \texttt{covarian}*, \texttt{np.cov(}, \texttt{linalg.eig(h)(}, \texttt{linalg.cholesky(}, \texttt{C = np.eye}\\
    step-size adaptation & in-place scaling of \texttt{sigma}, \texttt{step(\_size)} or \texttt{mutation\_strength} (\texttt{*=}, \texttt{/=}); \texttt{success\_rate}, \texttt{one\_fifth}, \texttt{1/5}\\
    restart & \texttt{restart}\\
    simulated annealing & \texttt{temperature}, \texttt{temp}, \texttt{anneal}, \texttt{cooling}\\
    local search & \texttt{local\_search}, \texttt{local\_refine}, \texttt{nelder}, \texttt{hill\_climb}, \texttt{pattern\_search}, \texttt{coordinate\_search}/\texttt{descent}, \texttt{scipy.optimize}, \texttt{minimize(}\\
    gradient & \texttt{gradient}, \texttt{grad}, \texttt{finite\_diff}, \texttt{np.gradient(}\\
    L\'evy flight & \texttt{levy}, \texttt{mantegna}\\
    elitism & \texttt{elit}*\\
    archive & \texttt{archive}\\
    opposition-based learning & \texttt{opposit}*\\
    surrogate model & \texttt{surrogate}, \texttt{gaussian\_process}, \texttt{GaussianProcess}, \texttt{kriging}, \texttt{rbf}\\
    quasi-random initialisation & \texttt{latin}, \texttt{lhs}, \texttt{sobol}, \texttt{halton}, \texttt{qmc}\\
    tournament selection & \texttt{tournament}\\
    adaptive parameters & \texttt{self\_adapt}*, \texttt{adaptive\_}*, \texttt{jade}, \texttt{shade}, \texttt{mu\_F}, \texttt{mu\_CR}\\
    \bottomrule
  \end{tabular}
\end{table}

\FloatBarrier
\section{Steering in Single Generations}\label{app:steering}

\paragraph{The exploration dial.}
Table~\ref{tab:dial} reports the measured exploration across steering strengths on MA-BBOB prompts. It covers Qwen3-8B and directions re-derived on Qwen3-14B, alongside norm-matched random directions. The dial slopes are positive for both models, whereas random directions remain near zero. For comparison, the bottom rows show the prompt sentences used to elicit the contrastive corpus; these shift exploration further, from 22\% to 67\%. Note that the Qwen3-14B layer-17 dial is non-monotonic at negative strengths (30\% at $-0.4$ versus 25\% at $-0.2$).

%% copied from ../sections/gen (generated by figures/make_appendix.py), restyled for arXiv
\begin{table}[htbp]
  \caption{The exploration dial in single generations on 32 MA-BBOB prompts (initial and refine), with two offspring per prompt and strength. The first columns give the mean measured exploration (\%) of the working offspring per strength. The slopes per unit strength of exploration and of the share of population-based code use prompt fixed effects, with 95\% CIs over prompts (bold: Excludes 0). The last column is the failure rate at strengths $-0.4$ and $+0.4$. The Qwen3-14B directions are re-derived on its own activations. Bottom: The prompt sentences that elicited the corpus, on 24 initial prompts each.}
  \label{tab:dial}
  \small
  \setlength{\tabcolsep}{5pt}
  \begin{tabular}{lrrrrrlll}
    \toprule
    Direction & $-0.4$ & $-0.2$ & $+0.2$ & $+0.4$ & none / mean & expl./unit & pop./unit & fail $\pm0.4$\\
    \midrule
    \multicolumn{9}{l}{\emph{Qwen3-8B}}\\
    none & -- & -- & -- & -- & 34 &  &  & 0.17\\
    dial L27 & 28 & 37 & 41 & 47 & \textbf{+20} [+6, +36] & \textbf{+0.50} [+0.31, +0.70] & 0.22/0.34\\
    random L27 & 32 & 35 & 36 & 34 & $-$3 [$-$14, +8] & +0.08 [$-$0.04, +0.21] & 0.23/0.19\\
    \midrule
    \multicolumn{9}{l}{\emph{Qwen3-14B}}\\
    none & -- & -- & -- & -- & 33 &  &  & 0.09\\
    dial L17 & 30 & 25 & 43 & 53 & \textbf{+28} [+13, +44] & \textbf{+0.17} [+0.05, +0.30] & 0.19/0.29\\
    dial L30 & 37 & 30 & 38 & 45 & \textbf{+14} [+4, +25] & \textbf{+0.26} [+0.14, +0.41] & 0.31/0.11\\
    random L17 & 33 & 36 & 33 & 36 & +1 [$-$13, +14] & $-$0.00 [$-$0.14, +0.13] & 0.28/0.14\\
    random L30 & 40 & 34 & 27 & 30 & $-$12 [$-$28, +2] & $-$0.06 [$-$0.20, +0.06] & 0.16/0.14\\
    \midrule
    \multicolumn{9}{l}{\emph{Qwen3-8B, prompt sentence (24 initial prompts each)}}\\
    none & -- & -- & -- & -- & 43 &  &  & 0.25\\
    exploit sentence & -- & -- & -- & -- & 22 &  &  & 0.17\\
    explore sentence & -- & -- & -- & -- & 67 &  &  & 0.21\\
    \bottomrule
  \end{tabular}
\end{table}

\paragraph{Contrastive concept levers.}
Table~\ref{tab:levers} lists the ten contrastive directions targeting rare concepts. Four levers successfully insert their target concept at one of the two tested strengths, while the remaining six alter failure rates without inducing the concept. Even effective levers increase failures. At strength 0.5, most directions raise the failure rate by at least 0.25—matching the impact of a norm-matched random direction (+0.25). Thus, much of this failure penalty is non-specific to the target concept.

%% copied from ../sections/gen (generated by figures/make_appendix.py), restyled for arXiv
\begin{table}[htbp]
  \caption{Contrastive concept directions at layer 15 (mean difference of algorithms with and without the concept, 16 prompts per strength). The columns give the change in the rate of the concept in the generated code, with 95\% bootstrap CI, and in the failure rate, at strengths 0.3 and 0.5 of the residual norm.}
  \label{tab:levers}
  \small
  \setlength{\tabcolsep}{5pt}
  \begin{tabular}{lllll}
    \toprule
     & \multicolumn{2}{c}{strength 0.3} & \multicolumn{2}{c}{strength 0.5}\\ Direction & $\Delta$ concept & $\Delta$ fail & $\Delta$ concept & $\Delta$ fail\\
    \midrule
    archive & +0.00 [+0.00, +0.00] & +0.25 & +0.06 [+0.00, +0.19] & +0.62\\
    covariance & \textbf{+0.31} [+0.12, +0.56] & +0.19 & \textbf{+0.38} [+0.12, +0.62] & +0.25\\
    levy flight & +0.00 [+0.00, +0.00] & +0.25 & +0.00 [+0.00, +0.00] & +0.38\\
    local search & \textbf{+0.31} [+0.12, +0.56] & +0.19 & +0.19 [+0.00, +0.38] & +0.56\\
    opposition & +0.00 [+0.00, +0.00] & +0.06 & +0.00 [+0.00, +0.00] & +0.56\\
    quasi random init & +0.00 [+0.00, +0.00] & +0.06 & +0.00 [+0.00, +0.00] & +0.06\\
    restart & +0.19 [+0.00, +0.38] & +0.38 & +0.19 [+0.00, +0.38] & +0.38\\
    simulated annealing & +0.25 [+0.00, +0.50] & +0.12 & \textbf{+0.38} [+0.12, +0.62] & +0.31\\
    surrogate & +0.12 [+0.00, +0.31] & +0.31 & \textbf{+0.44} [+0.19, +0.69] & +0.56\\
    tournament selection & +0.00 [+0.00, +0.00] & +0.12 & +0.00 [+0.00, +0.00] & +0.44\\
    \bottomrule
  \end{tabular}
  \\[2pt]\raggedright\footnotesize Unsteered failure rate 0.12. Random direction at the same norm: $\Delta$ fail $-$0.06 (0.3), +0.25 (0.5).
\end{table}

\paragraph{Generalisation problems.}
Table~\ref{tab:transfer} presents the dial's slopes per unit strength across the generalisation problems. The design-space features (population, DE, local search, and gradient) shift on every problem. In contrast, the behavioral metrics (exploration and intensification) do not change significantly on any problem, with the largest shift occurring on $f_{20}$ (+21). Code quality improves with steering strength on $f_{2}$ and $f_{9}$.

On Bragg, failure rates decrease as steering strength increases ($-0.30$ per unit, pooled across initial and refine prompts). The exploit direction frequently breaks the code: at $-0.4$, 84\% of both initial and refine algorithms fail, compared to 63\% and 44\% when unsteered, and 63\% and 56\% at $+0.4$. In the closed loop (Table~\ref{tab:bragg}), steered initial populations fail at rates similar to unsteered ones: 44\% at $+0.3$ and 62\% at $-0.3$, versus 58\% for control and 65\% for the adaptive dial.

\FloatBarrier
\section{Steered \llamea: Full Results}\label{app:loop}

\paragraph{MA-BBOB\@.}
Table~\ref{tab:mabbob-b200} reports paired comparisons at 100 and 200 evaluations, including the area under the best-so-far curve, the number of seeds outperforming control, and three inter-configuration contrasts. Table~\ref{tab:mabbob-search} details the search statistics over the first 100 evaluations. The exploit dial reduces intensification while increasing the measured exploration of final algorithms, meaning its code explores broadly without intensifying. While text prompts shift exploration in the intended direction, they generate the fewest distinct algorithm families.

These statistics distinguish outer from inner exploration. The explore dial increases measured (inner) exploration by 8 points (CI 4 to 13), but the exploit dial (+11, CI 0 to 23) and the random direction (+12, CI 2 to 22) do so as well. Because evolutionary selection retains different algorithms in each configuration, the inner metric reflects surviving candidates rather than the dial's sign. Moreover, this metric is defined only for working offspring; counting failed offspring as 0\% exploration, the explore dial adds 6 points (CI 3 to 10) and the exploit dial adds 10 (CI $-1$ to 20). Family counts and concept diversity (mean pairwise Jaccard distance) can also diverge: the exploit dial produces the fewest families, yet those families are more distinct from one another (0.54 versus 0.47).

Table~\ref{tab:mabbob-concepts} shows the concepts generated by each configuration. Both the explore dial and annealing produce population-based DE with crossover. Conversely, the exploit dial nearly eliminates DE, crossover, and elitism. The exploit prompt induces step-size adaptation and covariance learning, directly echoing the wording of its instruction.

Selecting the best of 200 algorithms on 10 training instances risks overfitting (the winner's curse). We therefore re-evaluated each run's best algorithm on 100 held-out MA-BBOB instances (20--119). All configurations drop by roughly 0.09 \aocc{} due to instance differences, while the overall ranking holds (training-to-test correlation of 0.81 to 0.90). At a budget of 200, the adaptive dial gains +0.13 \aocc{} (CI 0.05 to 0.23) over control on held-out instances, and the explore dial gains +0.11 (0.03 to 0.19), while the exploit dial loses $-0.11$ ($-0.21$ to $-0.01$). Two best algorithms—one from control and one from the exploit prompt—crashed on a held-out instance and were scored as 0. Excluding that control seed yields held-out gains of +0.09 (0.04 to 0.14) for the adaptive dial and +0.09 (0.01 to 0.16) for the explore dial.

%% copied from ../sections/gen (generated by figures/make_appendix.py), restyled for arXiv
\begin{table}[htbp]
  \caption{Steered \llamea on MA-BBOB: Mean best \aocc after 100 and 200 evaluations and area under the best-so-far curve (200), with the paired difference to control and the number of seeds on which the configuration beats control. Bold: 95\% bootstrap CI excludes 0. Gain: Mean improvement of the best from 100 to 200. Lower block: Paired contrasts at 200.}
  \label{tab:mabbob-b200}
  \small
  \setlength{\tabcolsep}{5pt}
  \begin{tabular}{lrlllr}
    \toprule
    Configuration & seeds & best@100 ($\Delta$, wins) & best@200 ($\Delta$, wins) & area@200 ($\Delta$, wins) & gain\\
    \midrule
    control & 16 & 0.64 & 0.68 & 0.60 & 0.042\\
    adaptive dial & 16 & 0.70 (+0.06, 11) & 0.75 (\textbf{+0.08}, 12) & 0.65 (+0.05, 10) & 0.055\\
    dial explore & 16 & 0.66 (+0.02, 8) & 0.73 (+0.05, 10) & 0.64 (+0.04, 10) & 0.068\\
    dial exploit & 16 & 0.40 (\textbf{$-$0.24}, 3) & 0.49 (\textbf{$-$0.19}, 2) & 0.39 (\textbf{$-$0.21}, 3) & 0.087\\
    dial anneal & 16 & 0.62 ($-$0.01, 6) & 0.70 (+0.02, 6) & 0.60 ($-$0.00, 6) & 0.080\\
    random dir. & 16 & 0.58 ($-$0.06, 6) & 0.66 ($-$0.02, 8) & 0.55 ($-$0.05, 6) & 0.082\\
    prompt explore & 16 & 0.62 ($-$0.02, 7) & 0.69 (+0.01, 7) & 0.58 ($-$0.02, 7) & 0.070\\
    prompt exploit & 16 & 0.59 ($-$0.05, 6) & 0.63 ($-$0.05, 5) & 0.56 ($-$0.04, 6) & 0.042\\
    \midrule
    dial explore $-$ exploit & 16 & & \textbf{+0.24} [+0.16, +0.32] (14) & & \\
    prompt explore $-$ exploit & 16 & & +0.06 [$-$0.00, +0.12] (11) & & \\
    calibrated $-$ adaptive dial & 8 & & $-$0.05 [$-$0.13, +0.03] (3) & & \\
    \bottomrule
  \end{tabular}
\end{table}

%% copied from ../sections/gen (generated by figures/make_appendix.py), restyled for arXiv
\begin{table}[htbp]
  \caption{Search statistics of steered \llamea on MA-BBOB over the first 100 evaluations (16 seeds; anneal and the random direction 8, from their budget-100 runs, since their 16 budget-200 runs follow a different schedule): Failure rate, number of algorithm families, concept diversity, and measured exploration (working offspring) and intensification of the generated algorithms. In brackets: Paired difference to control. Bold: 95\% CI excludes 0.}
  \label{tab:mabbob-search}
  \small
  \setlength{\tabcolsep}{5pt}
  \begin{tabular}{llllll}
    \toprule
    Configuration & fail & families & div. & expl.\,\% & intens.\\
    \midrule
    control & 0.17 & 26.4 & 0.47 & 23.9 & 0.63\\
    adaptive dial & 0.22 (\textbf{+0.06}) & 32.9 (\textbf{+6.4}) & 0.55 (\textbf{+0.08}) & 29.6 (+5.7) & 0.60 ($-$0.03)\\
    dial explore & 0.17 (+0.01) & 28.1 (+1.7) & 0.42 ($-$0.05) & 32.3 (\textbf{+8.4}) & 0.56 ($-$0.07)\\
    dial exploit & 0.16 ($-$0.01) & 17.9 (\textbf{$-$8.5}) & 0.54 (\textbf{+0.07}) & 35.3 (+11.4) & 0.41 (\textbf{$-$0.22})\\
    dial anneal & 0.14 ($-$0.02) & 27.8 (+2.0) & 0.45 ($-$0.04) & 28.8 (+6.3) & 0.57 ($-$0.09)\\
    random dir. & 0.20 (+0.05) & 23.1 ($-$2.6) & 0.51 (+0.03) & 34.1 (\textbf{+11.6}) & 0.55 (\textbf{$-$0.11})\\
    prompt explore & 0.18 (+0.02) & 14.2 (\textbf{$-$12.2}) & 0.53 (+0.06) & 43.2 (\textbf{+19.3}) & 0.52 (\textbf{$-$0.11})\\
    prompt exploit & 0.13 ($-$0.03) & 19.3 (\textbf{$-$7.1}) & 0.47 (+0.00) & 24.1 (+0.2) & 0.66 (+0.03)\\
    \bottomrule
  \end{tabular}
\end{table}

%% copied from ../sections/gen (generated by figures/make_appendix.py), restyled for arXiv
\begin{table}[htbp]
  \caption{Concepts in the generated algorithms on MA-BBOB: Percentage of the algorithms of a configuration that contain the concept (pop.: Population, DE: Differential evolution, cross.: Crossover, elit.: Elitism, grad.: Gradient, step: Step-size adaptation, cov.: Covariance, LS: Local search, SA: Simulated annealing, PSO: Particle swarm).}
  \label{tab:mabbob-concepts}
  \small
  \setlength{\tabcolsep}{5pt}
  \begin{tabular}{lrrrrrrrrrr}
    \toprule
    Configuration & pop. & DE & cross. & elit. & grad. & step & cov. & LS & SA & PSO\\
    \midrule
    control & 67 & 37 & 28 & 17 & 66 & 35 & 11 & 4 & 1 & 19\\
    adaptive dial & 82 & 49 & 43 & 27 & 42 & 37 & 19 & 8 & 0 & 11\\
    dial explore & 95 & 75 & 81 & 40 & 40 & 3 & 4 & 19 & 0 & 7\\
    dial exploit & 25 & 1 & 1 & 0 & 58 & 54 & 12 & 2 & 18 & 2\\
    dial anneal & 93 & 63 & 64 & 28 & 52 & 13 & 11 & 29 & 0 & 8\\
    random dir. & 55 & 11 & 11 & 5 & 74 & 48 & 11 & 3 & 0 & 16\\
    prompt explore & 67 & 13 & 15 & 15 & 18 & 25 & 10 & 13 & 0 & 0\\
    prompt exploit & 28 & 6 & 0 & 12 & 44 & 84 & 45 & 15 & 0 & 2\\
    \bottomrule
  \end{tabular}
\end{table}

\begin{figure}[t]
  \centering
  \includegraphics[width=\textwidth]{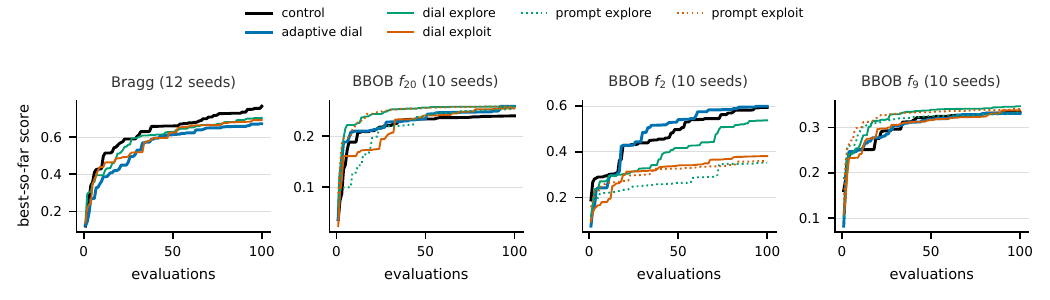}
  \caption{Best-so-far score of the steered \llamea configurations on the transfer
    problems, mean over seeds (\aocc). The prompt configurations
    were run on BBOB only.}
  \Description{Four line plots over 100 evaluations. On Bragg, control
    ends highest at about 0.77 and the dial configurations at 0.67 to
    0.70. On f20 and f9 all configurations end close
    together. On f2, control and the adaptive dial reach about 0.6, the
    explore dial 0.54 and the exploit and prompt configurations below 0.4.}
  \label{fig:curves-transfer}
\end{figure}

\paragraph{BBOB and Bragg\@.}
Table~\ref{tab:bbob-full} presents the paired results on the three BBOB functions, Table~\ref{tab:bragg} reports the Bragg results, and Fig.~\ref{fig:curves-transfer} plots the best-so-far curves. Across all three BBOB functions, the exploit dial and both prompt variants reduce family counts by 8 to 18, and the exploit direction eliminates DE. However, this loss of DE hurts fitness only on $f_{2}$, where DE is the optimal family.

\paragraph{Multiple comparisons.}
Table~\ref{tab:multiplicity} lists all closed-loop comparisons against control using exact sign-flip tests and Holm's correction. Across all 32 comparisons simultaneously, none survives correction. Within individual problems, three comparisons survive: the exploit dial on MA-BBOB at 100 and 200 evaluations, and the explore dial on $f_{9}$. On Bragg (12 seeds), no comparison survives and equivalence bounds remain wide (0.11--0.17). Conversely, the bounds on $f_{20}$ and $f_{9}$ are tight (at most 0.05 and 0.02), indicating that the configurations are practically equivalent on those functions.

%% copied from ../sections/gen (generated by figures/make_appendix.py), restyled for arXiv
\begin{table}[htbp]
  \caption{Every configuration compared with control on the best score of the run, paired by seed. The columns give the mean difference with its 95\% bootstrap CI, the equivalence bound (the largest $|\Delta|$ inside the 90\% CI, TOST at $\alpha=0.05$), the exact two-sided sign-flip $p$, and Holm's correction within the problem and over all 32 comparisons. Bold: Holm within the problem $<0.05$.}
  \label{tab:multiplicity}
  \small
  \setlength{\tabcolsep}{5pt}
  \begin{tabular}{lllllrrr}
    \toprule
    Problem & Configuration & seeds & $\Delta$ [95\% CI] & equiv. & $p$ & Holm (prob.) & Holm (all)\\
    \midrule
    MA-BBOB @200 & adaptive dial & 16 & +0.076 [+0.020, +0.133] & 0.125 & 0.021 & 0.127 & 0.61\\
     & dial anneal & 16 & +0.024 [$-$0.069, +0.110] & 0.098 & 0.613 & 1.000 & 1.00\\
     & dial exploit & 16 & $-$0.193 [$-$0.302, $-$0.076] & 0.284 & 0.007 & \textbf{0.049} & 0.21\\
     & dial explore & 16 & +0.049 [$-$0.041, +0.133] & 0.121 & 0.305 & 1.000 & 1.00\\
     & prompt exploit & 16 & $-$0.048 [$-$0.120, +0.034] & 0.108 & 0.248 & 1.000 & 1.00\\
     & prompt explore & 16 & +0.008 [$-$0.069, +0.080] & 0.068 & 0.846 & 1.000 & 1.00\\
     & random dir. & 16 & $-$0.019 [$-$0.106, +0.067] & 0.094 & 0.696 & 1.000 & 1.00\\
    \midrule
    MA-BBOB @100 & adaptive dial & 16 & +0.063 [$-$0.015, +0.146] & 0.130 & 0.158 & 0.951 & 1.00\\
     & dial anneal & 16 & $-$0.015 [$-$0.126, +0.102] & 0.111 & 0.812 & 1.000 & 1.00\\
     & dial exploit & 16 & $-$0.238 [$-$0.348, $-$0.121] & 0.330 & 0.002 & \textbf{0.017} & 0.07\\
     & dial explore & 16 & +0.022 [$-$0.077, +0.124] & 0.108 & 0.684 & 1.000 & 1.00\\
     & prompt exploit & 16 & $-$0.049 [$-$0.133, +0.042] & 0.119 & 0.298 & 1.000 & 1.00\\
     & prompt explore & 16 & $-$0.021 [$-$0.125, +0.081] & 0.108 & 0.704 & 1.000 & 1.00\\
     & random dir. & 16 & $-$0.059 [$-$0.161, +0.042] & 0.145 & 0.288 & 1.000 & 1.00\\
    \midrule
    Bragg & adaptive dial & 12 & $-$0.094 [$-$0.185, +0.001] & 0.170 & 0.084 & 0.176 & 1.00\\
     & dial exploit & 12 & $-$0.074 [$-$0.180, +0.010] & 0.159 & 0.177 & 0.177 & 1.00\\
     & dial explore & 12 & $-$0.062 [$-$0.119, $-$0.009] & 0.110 & 0.059 & 0.176 & 1.00\\
    \midrule
    BBOB $f_{20}$ & adaptive dial & 10 & +0.019 [$-$0.002, +0.054] & 0.051 & 0.240 & 0.859 & 1.00\\
     & dial exploit & 10 & +0.014 [$-$0.005, +0.047] & 0.045 & 0.607 & 1.000 & 1.00\\
     & dial explore & 10 & +0.018 [$-$0.001, +0.050] & 0.047 & 0.172 & 0.859 & 1.00\\
     & prompt exploit & 10 & +0.018 [$-$0.001, +0.051] & 0.047 & 0.178 & 0.859 & 1.00\\
     & prompt explore & 10 & +0.014 [$-$0.005, +0.048] & 0.046 & 0.768 & 1.000 & 1.00\\
    \midrule
    BBOB $f_{2}$ & adaptive dial & 10 & +0.005 [$-$0.199, +0.214] & 0.180 & 0.965 & 0.965 & 1.00\\
     & dial exploit & 10 & $-$0.212 [$-$0.395, +0.009] & 0.368 & 0.088 & 0.352 & 1.00\\
     & dial explore & 10 & $-$0.056 [$-$0.171, +0.051] & 0.149 & 0.369 & 0.738 & 1.00\\
     & prompt exploit & 10 & $-$0.234 [$-$0.423, $-$0.003] & 0.396 & 0.076 & 0.352 & 1.00\\
     & prompt explore & 10 & $-$0.241 [$-$0.442, $-$0.018] & 0.414 & 0.070 & 0.352 & 1.00\\
    \midrule
    BBOB $f_{9}$ & adaptive dial & 10 & $-$0.002 [$-$0.009, +0.003] & 0.008 & 0.596 & 1.000 & 1.00\\
     & dial exploit & 10 & +0.004 [$-$0.004, +0.013] & 0.011 & 0.367 & 1.000 & 1.00\\
     & dial explore & 10 & +0.013 [+0.007, +0.020] & 0.019 & 0.002 & \textbf{0.010} & 0.06\\
     & prompt exploit & 10 & +0.007 [$-$0.002, +0.017] & 0.015 & 0.195 & 0.781 & 1.00\\
     & prompt explore & 10 & +0.000 [$-$0.012, +0.013] & 0.011 & 0.982 & 1.000 & 1.00\\
    \bottomrule
  \end{tabular}
\end{table}

%% copied from ../sections/gen (generated by figures/make_appendix.py), restyled for arXiv
\begin{table}[htbp]
  \caption{Steered \llamea on mini-Bragg (12 seeds, 100 evaluations): Best \aocc, failure rate, number of families, concept diversity and failure rate of the initial population. In brackets: Paired difference to control. Bold: 95\% CI excludes 0.}
  \label{tab:bragg}
  \small
  \setlength{\tabcolsep}{5pt}
  \begin{tabular}{llllll}
    \toprule
    Configuration & best & fail & families & concept div. & init.\ fail\\
    \midrule
    control & 0.765 & 0.29 & 32.4 & 0.45 & 0.58\\
    adaptive dial & 0.671 ($-$0.094) & 0.31 (+0.03) & 30.2 ($-$2.2) & 0.40 ($-$0.05) & 0.65\\
    dial explore & 0.702 (\textbf{$-$0.062}) & 0.32 (+0.03) & 30.0 ($-$2.4) & 0.40 ($-$0.05) & 0.44\\
    dial exploit & 0.690 ($-$0.074) & 0.43 (\textbf{+0.14}) & 25.0 (\textbf{$-$7.4}) & 0.42 ($-$0.03) & 0.62\\
    \bottomrule
  \end{tabular}
\end{table}

%% copied from ../sections/gen (generated by figures/make_appendix.py), restyled for arXiv
\begin{table}[htbp]
  \caption{Steered \llamea on BBOB in 20-D (10 seeds, 100 evaluations, training instances): Best \aocc, area under the best-so-far curve, failure rate, families written, measured exploration and the share of DE code (\%). In brackets: Paired difference to control. Bold: 95\% CI excludes 0.}
  \label{tab:bbob-full}
  \small
  \setlength{\tabcolsep}{5pt}
  \begin{tabular}{lllllll}
    \toprule
    Configuration & best & area & fail & families & expl.\,\% & DE\\
    \midrule
    \multicolumn{7}{l}{\emph{BBOB $f_{20}$, 20-D}}\\
    control & 0.240 & 0.222 & 0.16 & 27.4 & 39.5 & 20\\
    adaptive dial & 0.259 (+0.019) & 0.231 (+0.009) & 0.23 (\textbf{+0.07}) & 30.3 (+2.9) & 44.2 (+4.7) & 26\\
    dial explore & 0.258 (+0.018) & 0.247 (\textbf{+0.025}) & 0.19 (+0.03) & 24.9 ($-$2.5) & 36.7 ($-$2.8) & 37\\
    dial exploit & 0.255 (+0.014) & 0.220 ($-$0.001) & 0.11 (\textbf{$-$0.05}) & 15.9 (\textbf{$-$11.5}) & 18.9 (\textbf{$-$20.6}) & 0\\
    prompt explore & 0.254 (+0.014) & 0.217 ($-$0.004) & 0.21 (\textbf{+0.04}) & 12.1 (\textbf{$-$15.3}) & 46.1 (+6.6) & 16\\
    prompt exploit & 0.259 (+0.018) & 0.246 (+0.025) & 0.09 (\textbf{$-$0.07}) & 17.0 (\textbf{$-$10.4}) & 20.3 (\textbf{$-$19.2}) & 1\\
    \midrule
    \multicolumn{7}{l}{\emph{BBOB $f_{2}$, 20-D}}\\
    control & 0.593 & 0.477 & 0.18 & 29.8 & 38.1 & 37\\
    adaptive dial & 0.598 (+0.005) & 0.491 (+0.014) & 0.21 (+0.04) & 32.6 (+2.8) & 42.3 (+4.2) & 60\\
    dial explore & 0.537 ($-$0.056) & 0.401 ($-$0.076) & 0.22 (\textbf{+0.04}) & 25.6 (\textbf{$-$4.2}) & 50.0 (+11.9) & 54\\
    dial exploit & 0.381 ($-$0.212) & 0.321 ($-$0.157) & 0.17 ($-$0.01) & 20.7 (\textbf{$-$9.1}) & 29.8 ($-$8.3) & 5\\
    prompt explore & 0.352 (\textbf{$-$0.241}) & 0.278 (\textbf{$-$0.199}) & 0.19 (+0.01) & 14.2 (\textbf{$-$15.6}) & 47.4 (+9.3) & 22\\
    prompt exploit & 0.359 ($-$0.234) & 0.315 ($-$0.162) & 0.14 ($-$0.04) & 22.2 (\textbf{$-$7.6}) & 26.0 ($-$12.1) & 8\\
    \midrule
    \multicolumn{7}{l}{\emph{BBOB $f_{9}$, 20-D}}\\
    control & 0.333 & 0.305 & 0.19 & 31.4 & 36.6 & 46\\
    adaptive dial & 0.331 ($-$0.002) & 0.304 ($-$0.001) & 0.18 ($-$0.00) & 27.9 ($-$3.5) & 33.6 ($-$2.9) & 27\\
    dial explore & 0.347 (\textbf{+0.013}) & 0.322 (+0.017) & 0.18 ($-$0.01) & 29.0 ($-$2.4) & 36.2 ($-$0.3) & 28\\
    dial exploit & 0.337 (+0.004) & 0.303 ($-$0.001) & 0.13 (\textbf{$-$0.05}) & 18.0 (\textbf{$-$13.4}) & 25.8 ($-$10.8) & 7\\
    prompt explore & 0.333 (+0.000) & 0.316 (+0.011) & 0.20 (+0.02) & 13.5 (\textbf{$-$17.9}) & 35.9 ($-$0.7) & 20\\
    prompt exploit & 0.340 (+0.007) & 0.325 (\textbf{+0.020}) & 0.11 (\textbf{$-$0.07}) & 21.6 (\textbf{$-$9.8}) & 16.5 (\textbf{$-$20.1}) & 8\\
    \bottomrule
  \end{tabular}
\end{table}

\end{document}